\documentclass{article}

\usepackage{longcat_style}
\usepackage[utf8]{inputenc}
\usepackage[T1]{fontenc}
\usepackage{microtype}
\usepackage{graphicx}
\usepackage{array}
\usepackage{multirow}
\usepackage{subcaption}
\usepackage{booktabs}
\usepackage{makecell}
\usepackage{colortbl}
\usepackage{placeins}
\usepackage{float}
\usepackage{xcolor}
\usepackage{amsmath}
\usepackage{amssymb}
\usepackage{mathtools}
\usepackage{amsthm}
\usepackage{enumitem}
\usepackage{pifont}
\usepackage{listings}
\usepackage[most]{tcolorbox}
\usepackage{natbib}
\usepackage{xurl}
\usepackage[hidelinks]{hyperref}
\usepackage{algorithm}
\usepackage{algorithmic}

\hypersetup{
  pdftitle={From Failures to Evolution: Behavioral Rubrics for Self-Evolving Agent Harnesses},
  pdfauthor={Ruishan Fang, Xin Ye, Huaisheng Zhu, Bowen Ding, Jingang Wang, Zhengyu Chen, Tao Lin},
  pdfkeywords={Self-Evolving Agents, Harness Evolution, Recursive Self-Improvement, RSI, Behavioral Rubrics, LLM Agents}
}

\definecolor{darkred}{RGB}{150,0,0}
\definecolor{swecolor}{RGB}{253,240,240}
\definecolor{appcolor}{RGB}{242,242,253}
\definecolor{promptheader}{RGB}{42,68,94}
\definecolor{promptbody}{RGB}{248,250,252}

\newcommand{\score}[2]{#1{\scriptsize$\pm$#2}}

\newtcblisting{promptbox}[1]{
  enhanced,
  breakable,
  listing only,
  listing engine=listings,
  title={#1},
  fonttitle=\bfseries\normalsize,
  coltitle=white,
  colbacktitle=promptheader,
  colback=promptbody,
  colframe=promptheader,
  boxrule=1pt,
  arc=2.2mm,
  outer arc=2.2mm,
  toptitle=3pt,
  bottomtitle=3pt,
  left=3pt,
  right=3pt,
  top=3pt,
  bottom=3pt,
  before skip=5pt,
  after skip=8pt,
  listing options={
    basicstyle=\ttfamily\small,
    numbers=left,
    numberstyle=\scriptsize\color{black!65},
    numbersep=8pt,
    breaklines=true,
    breakatwhitespace=true,
    columns=fullflexible,
    keepspaces=true,
    showstringspaces=false,
    xleftmargin=1.7em
  }
}

\newtcolorbox{rubricbox}[1]{
  enhanced,
  title={#1},
  fonttitle=\bfseries\normalsize,
  coltitle=promptheader,
  colbacktitle=promptheader!8!white,
  colback=promptbody,
  colframe=promptheader!55!white,
  boxrule=0.5pt,
  arc=3pt,
  boxsep=1mm,
  left=8pt,
  right=8pt,
  top=6pt,
  bottom=6pt,
  toptitle=4pt,
  bottomtitle=4pt,
  before skip=7pt,
  after skip=0pt,
  before upper={\setlength{\parskip}{0pt}}
}

\title{From Failures to Evolution: Behavioral Rubrics for Self-Evolving Agent Harnesses}
\author{
Ruishan Fang\textsuperscript{1,2,3,*,$\dagger$}, Xin Ye\textsuperscript{4,3,*,$\dagger$},
Huaisheng Zhu\textsuperscript{3}, Bowen Ding\textsuperscript{1,2} \\
\textbf{Jingang Wang\textsuperscript{3}, Zhengyu Chen\textsuperscript{3,$\ddagger$},
Tao Lin\textsuperscript{2,$\ddagger$}} \\[4pt]
\textsuperscript{1}Zhejiang University \quad \textsuperscript{2}Westlake University \quad \textsuperscript{3}Meituan \\
\textsuperscript{4}University of the Chinese Academy of Sciences
}
\renewcommand{\shorttitle}{From Failures to Evolution: Behavioral Rubrics for Self-Evolving Agent Harnesses}
\renewcommand{\headeright}{}

\AtBeginDocument{\setlength{\parfillskip}{0pt plus 0.55\textwidth}}
\usepackage{caption}\DeclareCaptionJustification{fillmin}{\setlength{\parfillskip}{0pt plus 0.6\linewidth}}

\begin{document}
\addtocontents{toc}{\protect\setcounter{tocdepth}{-1}}
\maketitle
\begingroup
\renewcommand{\thefootnote}{\fnsymbol{footnote}}
\footnotetext[1]{Equal contribution.}
\footnotetext[2]{Work done during an internship at Meituan.}
\footnotetext[3]{Corresponding authors.}
\endgroup

\begin{abstract}
Large language model (LLM) agents increasingly rely on external agent harnesses that manage
context, tools, and execution strategies beyond the underlying model. Automated
\textbf{harness evolution} offers a practical path toward \textbf{recursive self-improvement
(RSI)} for \textbf{self-evolving agents}, continually enhancing agent capabilities without
updating model parameters. Although existing approaches leverage execution evidence and
structured feedback to iteratively modify agent systems, they typically lack an intermediate
behavioral specification that separates \textbf{what the agent should do} from \textbf{how the
harness realizes it}. Such a specification should capture desired behaviors, applicable
contexts, and boundary constraints while remaining independent of specific harness
implementations. We propose \textbf{rubric-guided harness evolution (RHE)}, which introduces
\textbf{behavioral rubrics} as an implementation-agnostic interface between execution evidence
and harness modifications. By decoupling behavioral objectives from concrete harness
realizations across prompts, memory, tools, and middleware, a single rubric can guide diverse
implementations of the same behavioral requirement. A \textbf{hierarchical experience memory}
further preserves the provenance among execution evidence, behavioral rubrics, and historical
realizations, enabling continual reuse across evolution iterations. We evaluate RHE on
\textbf{SWE-bench Verified} and \textbf{AppWorld} across three backbone models, where it
consistently outperforms existing harness-evolution and experience-based self-improvement
methods. Cross-environment transfer experiments further show that behavioral rubrics
discovered on SWE-bench Verified transfer effectively to AppWorld, demonstrating that
behavioral rubrics enable generalizable harness evolution for self-evolving agents beyond
trajectory-specific optimization.

\end{abstract}

\section{Introduction}
\label{sec:introduction}

\begin{figure}[htbp]
    \centering
    \includegraphics[width=\linewidth]{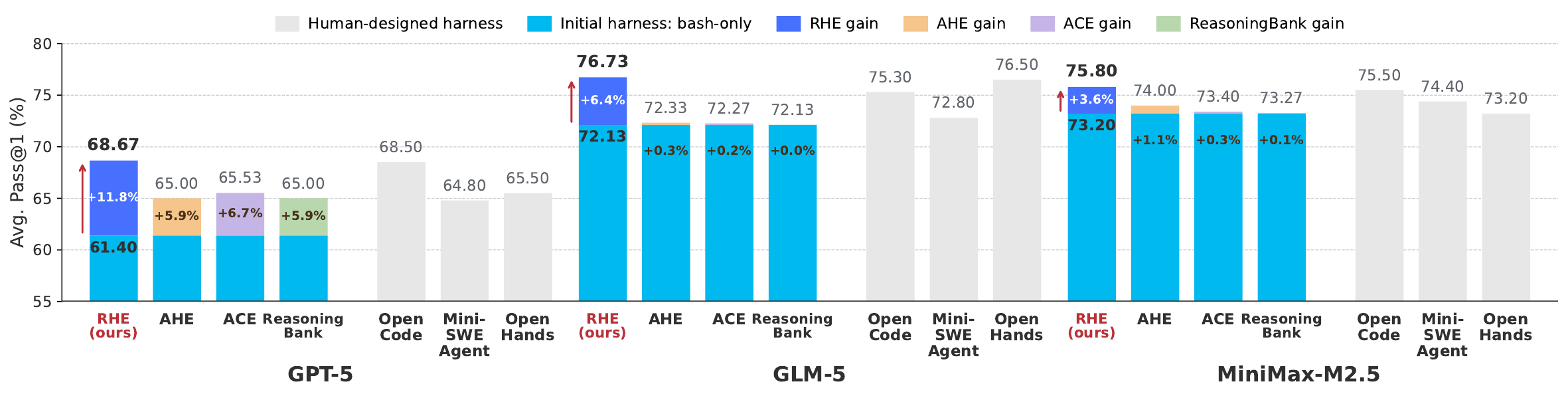}
    \caption{\textbf{Harness improvement over a shared bash-only initial harness on SWE-bench
Verified.} RHE/AHE perform harness evolution, while ACE/ReasoningBank update context or memory.
Gray bars show measured human-designed harness results. Percentages indicate gains over the
initial harness.}
    \label{fig:harness_comparison}
\end{figure}

Large language model (LLM) agents are increasingly deployed in complex interactive environments
\citep{yang2024sweagent,xu2026autolab,shen2024tools}. Their capabilities depend not only on the
reasoning ability of the underlying model but also on the harness that manages context, tool
interactions, and execution strategies
\citep{lopopolo2026harness,boluk2026harness,bockeler2026harness,young2025harness}. Automatically evolving these harnesses while keeping model parameters unchanged therefore
provides a practical path toward harness-level recursive self-improvement (RSI) for
self-evolving agents.

Recent studies have explored harness evolution, where agents analyze execution feedback and
generate modifications to improve future performance
\citep{lee2026metaharness,lin2026ahe,lou2026autoharness,wu2026harnessdev,jiang2026harnessevolve}.
However, effective harness evolution requires an intermediate representation of reusable
behavioral objectives, rather than directly mapping observed issues to concrete harness
modifications. Existing approaches leverage execution evidence and structured feedback, but do
not explicitly separate \textbf{what behavior should change} from \textbf{how that behavior is
implemented}.

Execution traces provide rich evidence of agent actions and environmental feedback
\citep{yao2023react,yang2024sweagent}, but transferring such evidence into reusable behavioral
requirements requires an additional abstraction step. For example, repeatedly rerunning a failed
regression test without changing the relevant code or investigating the failure reveals a
broader behavioral requirement: retries should be justified by meaningful changes or diagnostic
progress. Such requirements should guide future agent behavior without prescribing a specific
implementation.

We propose \textbf{rubric-guided harness evolution} (RHE), which introduces \textbf{behavioral
rubrics} as an intermediate design interface between execution evidence and harness
modifications (Figure~\ref{fig:methodology}). A behavioral rubric specifies what behavior should
change, when it applies, and its boundary constraints. By separating behavioral objectives from
concrete harness realizations, rubrics allow the same requirement to guide diverse modifications
across tools, prompts, memory, and other harness components.

To support continual evolution, we further introduce a \textbf{hierarchical experience memory}
that preserves the provenance among execution evidence, behavioral rubrics, and historical
harness realizations with their evaluation outcomes (Figure~\ref{fig:methodology}). Retrieved
rubrics and realizations provide references for future modifications, while newly collected
evidence and results update the memory for subsequent evolution rounds.

We evaluate RHE on \textbf{SWE-bench Verified} and \textbf{AppWorld} with three backbone models.
Our evaluation addresses three questions: (1) whether behavioral rubrics enable harness
modifications that generalize beyond individual execution trajectories, (2) whether
rubric-guided evolution improves agent task-solving performance, and (3) whether behavioral
rubrics transfer across environments.

Our main contributions are as follows:
\begin{itemize}[leftmargin=12pt,nosep]
\item We propose \textbf{behavioral rubric-guided harness evolution}, which introduces
behavioral rubrics as an implementation-agnostic interface between execution evidence and
harness realizations. By abstracting trajectory-level observations into reusable behavioral
requirements, RHE enables harness evolution beyond directly optimizing individual edits.

\item We introduce a \textbf{hierarchical experience memory} that preserves the relationships
among execution evidence, behavioral rubrics, and historical harness realizations with their
evaluation outcomes, enabling reuse of behavioral requirements and realization strategies across
evolution rounds.

\item We conduct extensive experiments on \textbf{SWE-bench Verified} and \textbf{AppWorld} with
three backbone models, demonstrating improved agent performance, diverse harness realizations,
and cross-environment transfer of behavioral rubrics.

\end{itemize}

\section{Related Work}

\subsection{Agent Harnesses and Scaffolded Agents}

Large language model agents rely on external scaffolding systems that mediate interaction with
environments through reasoning protocols, tools, context management, and execution control.
Early agent frameworks such as ReAct \citep{yao2023react}, Toolformer
\citep{schick2023toolformer}, and ToolLLM \citep{qin2023toolllm} demonstrate the importance of
external interaction mechanisms, while subsequent systems explore richer planning and execution
scaffolds \citep{wu2023autogen,hong2023metagpt,wang2024openhands}. In software engineering,
SWE-agent \citep{yang2024sweagent} further shows that agent interfaces and execution feedback
substantially affect coding-agent performance. These studies establish harness design as an
important factor beyond the underlying model itself.

\subsection{Self-Evolving Agents, Recursive Self-Improvement, and Experience Memory}

Self-evolving agents aim for continual, recursive self-improvement (RSI) by turning
interaction feedback and accumulated experience into better future behavior. Self-Refine \citep{madaan2023selfrefine} and Reflexion
\citep{shinn2023reflexion} leverage iterative reflection, while Voyager \citep{wang2023voyager}
learns reusable skills from interaction trajectories. Memory-based approaches further study
experience storage and reuse through long-term memory architectures
\citep{park2023generative,packer2023memgpt}, continual experience refinement
\citep{lin2025seagent}, reasoning memories \citep{ouyang2025reasoningbank}, and evolving context
playbooks \citep{zhang2025ace}. These approaches mainly improve agents through retrieved
information or guidance supplied to the model. In contrast, we use experience memory to preserve
the provenance among execution evidence, behavioral requirements, and harness realizations for
continual harness evolution.

\subsection{Automated Harness Evolution}

Recent studies investigate automatically improving the harness itself. Meta-Harness
\citep{lee2026metaharness} and AutoHarness \citep{lou2026autoharness} explore automated harness
optimization through iterative search and feedback. Agentic Harness Engineering (AHE)
\citep{lin2026ahe} introduces an observability-driven framework that extracts structured
trajectory evidence and evolves multiple harness components, including prompts, tools,
middleware, and memory. HarnessDev \citep{wu2026harnessdev} studies whether agents can create
and evolve their own harnesses, while HarnessEvolve \citep{jiang2026harnessevolve} investigates
iterative harness self-evolution through automated modification and evaluation. Co-Harness
\citep{chen2026coharness} further explores joint optimization of harness components and model
parameters.

These works collectively establish automated harness evolution as a promising paradigm. However,
an open challenge remains: how to represent reusable behavioral objectives independently of
specific harness implementations. Our work introduces behavioral rubrics as an intermediate
design interface that abstracts execution evidence into reusable behavioral requirements with
applicable contexts and boundaries, allowing the same objective to guide diverse harness
realizations.

\section{Methodology}
\label{sec:method}

\subsection{Overview}

We propose \textbf{behavioral rubric-guided harness evolution}, which
introduces behavioral rubrics as an intermediate design interface
between execution evidence and harness realizations.

\begin{figure}[t]
    \centering
    \includegraphics[width=\linewidth]{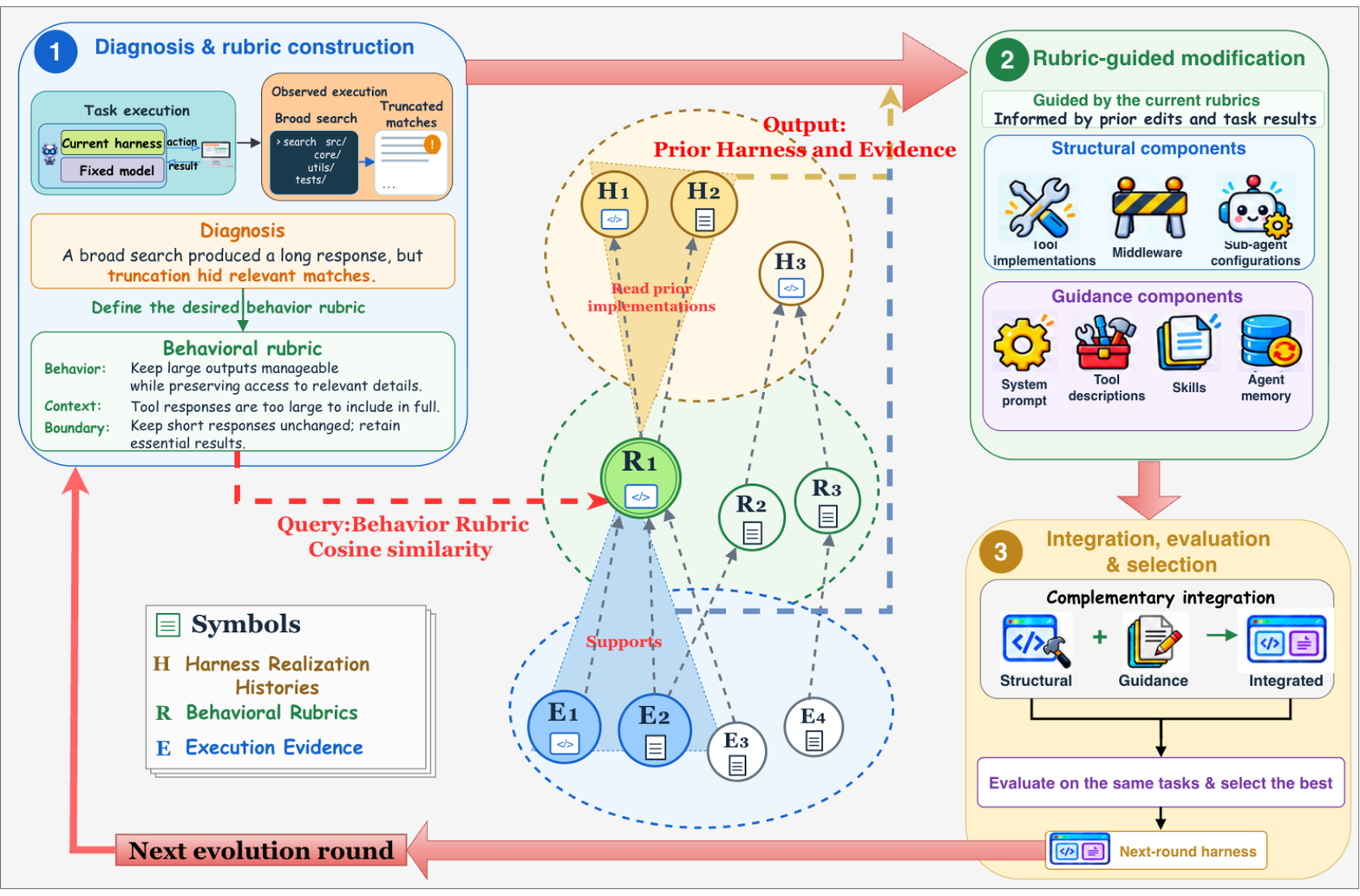}
    \caption{
    \textbf{Rubric-guided harness evolution with hierarchical experience memory.}
    (1) Execution trajectories are diagnosed and abstracted into behavioral
    rubrics with supporting evidence.
    (2) Each rubric serves as a query for similarity retrieval over stored
    rubrics. Evidence, prior harness realizations, and evaluation outcomes
    linked to retrieved rubrics are provided to structural and guidance editors.
    (3) Candidate harnesses, including compatible combinations of edits, are
    evaluated on the evolution set to select the next harness. The memory stores
    evidence--rubric and rubric--realization links across iterations.
    }
    \label{fig:methodology}
\end{figure}

As illustrated in Figure~\ref{fig:methodology}, the framework identifies
behavioral deficiencies in execution trajectories and abstracts the
resulting diagnoses into evidence-grounded behavioral rubrics. Each
current rubric retrieves similar historical
rubrics from hierarchical experience memory. Their linked execution
evidence and prior harness realizations provide references for editing.
In the figure's rubric-guided modification stage, the editor uses the
current rubric and these references to modify executable components such
as tools and middleware (\emph{structural modifications}), instructions
and contextual information such as system prompts and agent memory
(\emph{guidance modifications}), or both.
The resulting candidate harnesses are evaluated on the evolution set,
and the best-performing candidate is retained for the next iteration.
After $N$ evolution rounds, the retained harness $H_N$ is returned.
A round without an accepted improvement retains the current harness and
continues to the next round.

The key design separates \emph{what agent behavior should change} from
\emph{how the harness implements that change}. The center of
Figure~\ref{fig:methodology} depicts the links used to retrieve evidence
and prior realizations for the current harness edit.

\subsection{Behavioral Rubric Construction}
\label{sec:rubric}

At iteration $t$, executing the current harness $H_t$ with model $M$ on
task $x$ produces a trajectory
\begin{equation}
    \tau_x^t = \operatorname{Run}(M,H_t,x).
\end{equation}
The system analyzes this trajectory to identify the observed behavioral
deficiency, its execution context, and supporting evidence. It then
abstracts the diagnosis into a behavioral rubric
\begin{equation}
    \rho =
    \left(
    g_\rho,
    a_\rho,
    b_\rho,
    \mathcal{E}_\rho
    \right),
\end{equation}

where $g_\rho$ specifies the desired behavior, $a_\rho$ defines its
applicable context, $b_\rho$ describes boundary constraints, and
$\mathcal{E}_\rho$ records the supporting execution evidence.

Unlike a trajectory-specific failure description, a behavioral rubric
specifies the underlying behavioral change and the conditions under
which it applies, without prescribing a particular harness realization.
During continual evolution, new evidence may lead to rubric reuse,
refinement, or extension. This process maintains reusable behavioral
specifications as observations accumulate. The diagnosis schema and
rubric management procedure are detailed in
Appendix~\ref{app:rubric_details}.


\subsection{Harness Realization Guided by Behavioral Rubrics}
\label{sec:realization}

At each iteration, structural and guidance editors start from the same
parent harness $H_t$ and frozen rubric state. The selected rubrics
specify behavioral objectives; retrieved execution evidence grounds
their applicability, while historical realizations provide
implementation references (Section~\ref{sec:memory}). For realization type
$\beta\in\{\mathrm{str},\mathrm{gui}\}$, let $\mathcal{R}_t^\beta$
denote the rubrics selected for realization type $\beta$ and
$\mathcal{K}_t^\beta$ their retrieved context. The editor proposes
\begin{equation}
\Delta_t^\beta=G_\beta(H_t,\mathcal{R}_t^\beta,\mathcal{K}_t^\beta).
\end{equation}

Each round allocates one structural and one guidance candidate, both generated from $H_t$ and
the same frozen rubric state. If the two edits are complementary and mechanically compatible, an
integrator constructs one additional combined candidate. Thus a round has two standalone
candidates and at most one combined candidate. Each is evaluated once on the held-in set for
selection. If integration retains a standalone candidate, its existing score is reused without
reevaluation. For example, a rubric requiring verification before repeated actions may lead to
execution-monitoring middleware or to guidance that asks the agent to verify relevant state
changes before retrying. The realization space and candidate construction procedure are detailed
in Appendix~\ref{app:realization_details}.

\subsection{Continual Evolution with Hierarchical Experience Memory}
\label{sec:memory}

Because behavioral rubrics abstract away from individual trajectories,
continual evolution requires preserving their execution grounding and
realization history. We therefore maintain a hierarchical experience memory that
links execution evidence, behavioral rubrics, and historical harness
realizations.

Figure~\ref{fig:methodology} illustrates this organization. Execution
evidence records the observations that motivate and delimit each rubric;
historical realizations record alternative implementations of the
rubric's behavioral objective.

At each iteration, a current rubric $\rho$ queries the historical rubric
memory $\mathbb{M}_t^R$. With a frozen text encoder $f_\theta$ and text
concatenation $\oplus$, the retrieval is
\begin{equation}
\begin{aligned}
v_\rho &= f_\theta(g_\rho\oplus a_\rho\oplus b_\rho),\\
\mathcal{N}_t(\rho)
&= \operatorname{TopK}_{\rho'\in\mathbb{M}_t^R}
\operatorname{cos}(v_\rho,v_{\rho'}).
\end{aligned}
\end{equation}
The retrieval depth is three for each current rubric assembled from the round's trajectory
diagnoses. The three retrieved rubrics, including their applicable contexts and boundaries, and
their linked evidence and historical harness realizations with evaluation outcomes are passed to
the editors as references. New evidence, rubric revisions, and evaluated realizations are
subsequently added to memory. Appendix~\ref{app:memory} details the memory schema and retrieval
procedure, and Figure~\ref{fig:memory_case_study} illustrates its retrieval-to-edit pathway in a
case study.

\section{Experiments}
\label{sec:experiments}
\raggedbottom

\subsection{Experiment Setup}
\label{sec:experimental_setup}

\paragraph{Benchmarks and Comparisons.}
We evaluate harness evolution and experience-based agent improvement on SWE-bench Verified
\citep{swebench_verified} and AppWorld \citep{trivedi2024appworld} with GPT-5 \citep{gpt5},
GLM-5 \citep{glm5}, and MiniMax-M2.5 \citep{minimaxm25}. For each model and benchmark, all four
agent-improvement methods start from the same single-tool harness and use identical task
partitions. The tool is a shell interface on SWE-bench Verified and \texttt{execute\_code} on
AppWorld. We compare RHE with three agent improvement approaches: AHE \citep{lin2026ahe},
ReasoningBank \citep{ouyang2025reasoningbank}, and ACE \citep{zhang2025ace}. AHE represents
iterative harness evolution, whereas ReasoningBank and ACE represent experience-based adaptation
through memory and context updates. The shared initial harness provides a pre-update reference.
We also evaluate OpenCode, Mini-SWE-Agent, and OpenHands as human-designed reference harnesses
on SWE-bench Verified (Figure~\ref{fig:harness_comparison}).
Appendix~\ref{app:comparison_methods} describes the update procedures; task partitions and
evolution settings are detailed in Appendix~\ref{app:dataset_protocol} and
Appendix~\ref{app:resource}.

\paragraph{Evaluation Protocol.}
For each benchmark, tasks are partitioned into a held-in set for method updates and a held-out
set reserved for final evaluation. RHE and AHE evolve their harnesses on held-in tasks;
ReasoningBank and ACE use the same partition for their respective experience updates. All update
procedures, including experience extraction and memory or context updates, are restricted to the
held-in split. Each evolved harness is frozen and evaluated anew on both splits. Main comparison
scores summarize three evaluations of each frozen evolved harness. Ablation and transfer scores
instead summarize three independent evolution runs. Task partitions, metrics, and aggregation
rules are detailed in Appendices~\ref{app:dataset_protocol}, \ref{app:metrics},
and~\ref{app:repeatability}.

\clearpage
\subsection{Overall Agent Improvement Performance}

\begin{table}[H]

\centering

\small

\caption{
\textbf{Overall agent improvement performance.} Within each model and benchmark, all methods
share the same single-tool initial harness (shell on SWE-bench Verified; \texttt{execute\_code}
on AppWorld). RHE and AHE perform ten harness evolution rounds; ReasoningBank and ACE follow
their respective experience-update procedures. The right-hand columns report performance of each
method's evolved harness. Success rates are percentages (mean $\pm$ sample SD over three
evaluations); Overall is weighted by task count.}

\label{tab:harness-evolution}

\setlength{\tabcolsep}{4.9pt}
\renewcommand{\arraystretch}{1.15}

\newcommand{\baseline}[1]{\textit{#1}}

\newcommand{\oursmethod}[1]{\textbf{\textit{#1}}}

\newcommand{\rheresult}[1]{\textbf{\textcolor{darkred}{#1}}}

\begin{tabular}{
>{\centering\arraybackslash}m{1.65cm}
>{\raggedright\arraybackslash}m{2.45cm}
ccc@{\hspace{2.6em}}ccc
}

\toprule

\multirow{2}{*}{\textbf{Model}}
&
\multirow{2}{*}{\textbf{Method}}
&
\multicolumn{3}{c}{\textbf{Initial harness (Single Tool)}}
&
\multicolumn{3}{c}{\textbf{Evolved harness}}
\\

\cmidrule(lr){3-5}
\cmidrule(lr){6-8}

&
&
Held-in
&
Held-out
&
Overall
&
Held-in
&
Held-out
&
Overall
\\

\midrule


\rowcolor{swecolor}
\multicolumn{8}{c}{\textbf{\itshape SWE-bench Verified}}
\\


\multirow{4}{*}{\textbf{\small GLM-5}}

& \baseline{AHE} & \score{72.67}{0.67} & \score{71.90}{0.44} & \score{72.13}{0.31} & \score{75.33}{1.15} & \score{71.05}{1.57} & \score{72.33}{1.01} \\

& \baseline{ReasoningBank} & \score{72.67}{0.67} & \score{71.90}{0.44} & \score{72.13}{0.31} & \score{74.00}{0.67} & \score{71.33}{1.00} & \score{72.13}{0.81} \\

& \baseline{ACE} & \score{72.67}{0.67} & \score{71.90}{0.44} & \score{72.13}{0.31} & \score{72.89}{0.77} & \score{72.00}{0.76} & \score{72.27}{0.70} \\

& \oursmethod{RHE (Ours)} & \score{72.67}{0.67} & \score{71.90}{0.44} & \score{72.13}{0.31} & \rheresult{\score{76.89}{0.38}} & \rheresult{\score{76.67}{1.08}} & \rheresult{\score{76.73}{0.64}} \\

\midrule


\multirow{4}{*}{\textbf{\small GPT-5}}

& \baseline{AHE} & \score{61.33}{0.67} & \score{61.43}{0.29} & \score{61.40}{0.35} & \score{66.00}{1.15} & \score{64.57}{1.14} & \score{65.00}{0.87} \\

& \baseline{ReasoningBank} & \score{61.33}{0.67} & \score{61.43}{0.29} & \score{61.40}{0.35} & \score{66.44}{0.38} & \score{64.38}{0.72} & \score{65.00}{0.60} \\

& \baseline{ACE} & \score{61.33}{0.67} & \score{61.43}{0.29} & \score{61.40}{0.35} & \score{67.11}{1.02} & \score{64.86}{0.86} & \score{65.53}{0.83} \\

& \oursmethod{RHE (Ours)} & \score{61.33}{0.67} & \score{61.43}{0.29} & \score{61.40}{0.35} & \rheresult{\score{69.11}{1.02}} & \rheresult{\score{68.48}{0.92}} & \rheresult{\score{68.67}{0.95}} \\

\midrule


\multirow{4}{*}{\makecell[c]{\textbf{\small MiniMax-}\\\textbf{\small M2.5}}}

& \baseline{AHE} & \score{71.33}{0.67} & \score{74.00}{0.49} & \score{73.20}{0.40} & \score{75.33}{1.33} & \score{73.43}{1.43} & \score{74.00}{1.25} \\

& \baseline{ReasoningBank} & \score{71.33}{0.67} & \score{74.00}{0.49} & \score{73.20}{0.40} & \score{74.67}{1.15} & \score{72.67}{1.19} & \score{73.27}{0.99} \\

& \baseline{ACE} & \score{71.33}{0.67} & \score{74.00}{0.49} & \score{73.20}{0.40} & \score{74.00}{1.33} & \score{73.14}{1.31} & \score{73.40}{1.22} \\

& \oursmethod{RHE (Ours)} & \score{71.33}{0.67} & \score{74.00}{0.49} & \score{73.20}{0.40} & \rheresult{\score{77.33}{0.67}} & \rheresult{\score{75.14}{0.57}} & \rheresult{\score{75.80}{0.53}} \\

\midrule


\rowcolor{appcolor}
\multicolumn{8}{c}{\textbf{\itshape AppWorld}}
\\


\multirow{4}{*}{\textbf{\small GLM-5}}

& \baseline{AHE} & \score{73.33}{1.11} & \score{76.67}{1.11} & \score{75.00}{0.56} & \score{90.00}{1.11} & \score{86.67}{1.11} & \score{88.33}{0.96} \\

& \baseline{ReasoningBank} & \score{73.33}{1.11} & \score{76.67}{1.11} & \score{75.00}{0.56} & \score{89.63}{0.64} & \score{89.63}{0.64} & \score{89.63}{0.32} \\

& \baseline{ACE} & \score{73.33}{1.11} & \score{76.67}{1.11} & \score{75.00}{0.56} & \score{83.70}{0.64} & \score{82.59}{1.28} & \score{83.15}{0.85} \\

& \oursmethod{RHE (Ours)} & \score{73.33}{1.11} & \score{76.67}{1.11} & \score{75.00}{0.56} & \rheresult{\score{91.85}{1.70}} & \rheresult{\score{92.59}{0.64}} & \rheresult{\score{92.22}{0.56}} \\

\midrule


\multirow{4}{*}{\textbf{\small GPT-5}}

& \baseline{AHE} & \score{89.26}{1.28} & \score{89.63}{0.64} & \score{89.44}{0.56} & \score{91.85}{0.64} & \score{91.48}{1.28} & \score{91.67}{0.56} \\

& \baseline{ReasoningBank} & \score{89.26}{1.28} & \score{89.63}{0.64} & \score{89.44}{0.56} & \score{90.37}{0.64} & \score{89.63}{0.64} & \score{90.00}{0.56} \\

& \baseline{ACE} & \score{89.26}{1.28} & \score{89.63}{0.64} & \score{89.44}{0.56} & \score{91.11}{1.11} & \score{90.74}{1.28} & \score{90.93}{0.85} \\

& \oursmethod{RHE (Ours)} & \score{89.26}{1.28} & \score{89.63}{0.64} & \score{89.44}{0.56} & \rheresult{\score{93.70}{1.28}} & \rheresult{\score{93.33}{1.11}} & \rheresult{\score{93.52}{1.16}} \\

\midrule


\multirow{4}{*}{\makecell[c]{\textbf{\small MiniMax-}\\\textbf{\small M2.5}}}

& \baseline{AHE} & \score{56.67}{1.11} & \score{49.63}{1.70} & \score{53.15}{0.32} & \score{64.44}{1.92} & \score{55.19}{1.28} & \score{59.81}{0.85} \\

& \baseline{ReasoningBank} & \score{56.67}{1.11} & \score{49.63}{1.70} & \score{53.15}{0.32} & \score{64.07}{0.64} & \score{58.52}{0.64} & \score{61.30}{0.32} \\

& \baseline{ACE} & \score{56.67}{1.11} & \score{49.63}{1.70} & \score{53.15}{0.32} & \score{63.70}{1.28} & \score{52.96}{1.70} & \score{58.33}{0.96} \\

& \oursmethod{RHE (Ours)} & \score{56.67}{1.11} & \score{49.63}{1.70} & \score{53.15}{0.32} & \rheresult{\score{66.67}{1.11}} & \rheresult{\score{60.37}{1.28}} & \rheresult{\score{63.52}{1.16}} \\

\bottomrule

\end{tabular}

\end{table}

\paragraph{Overall Performance.}
Table~\ref{tab:harness-evolution} compares RHE with AHE, ReasoningBank, and ACE. The RHE overall
scores on SWE-bench Verified are 68.67\%, 76.73\%, 75.80\% for GPT-5, GLM-5, and MiniMax-M2.5,
respectively; the corresponding AppWorld values are 93.52\%, 92.22\%, 63.52\%. Across both
benchmarks and all three backbone models, RHE consistently provides the largest improvement in
overall success over the shared initial harness among the compared methods. Relative to the
shared initial harness, RHE's gains show that modifying the agent harness can enhance
performance without changing model weights. Figure~\ref{fig:harness_comparison} uses the same
SWE-bench scores.

\FloatBarrier

\begin{figure}[!t]
\centering
\includegraphics[width=0.90\linewidth]{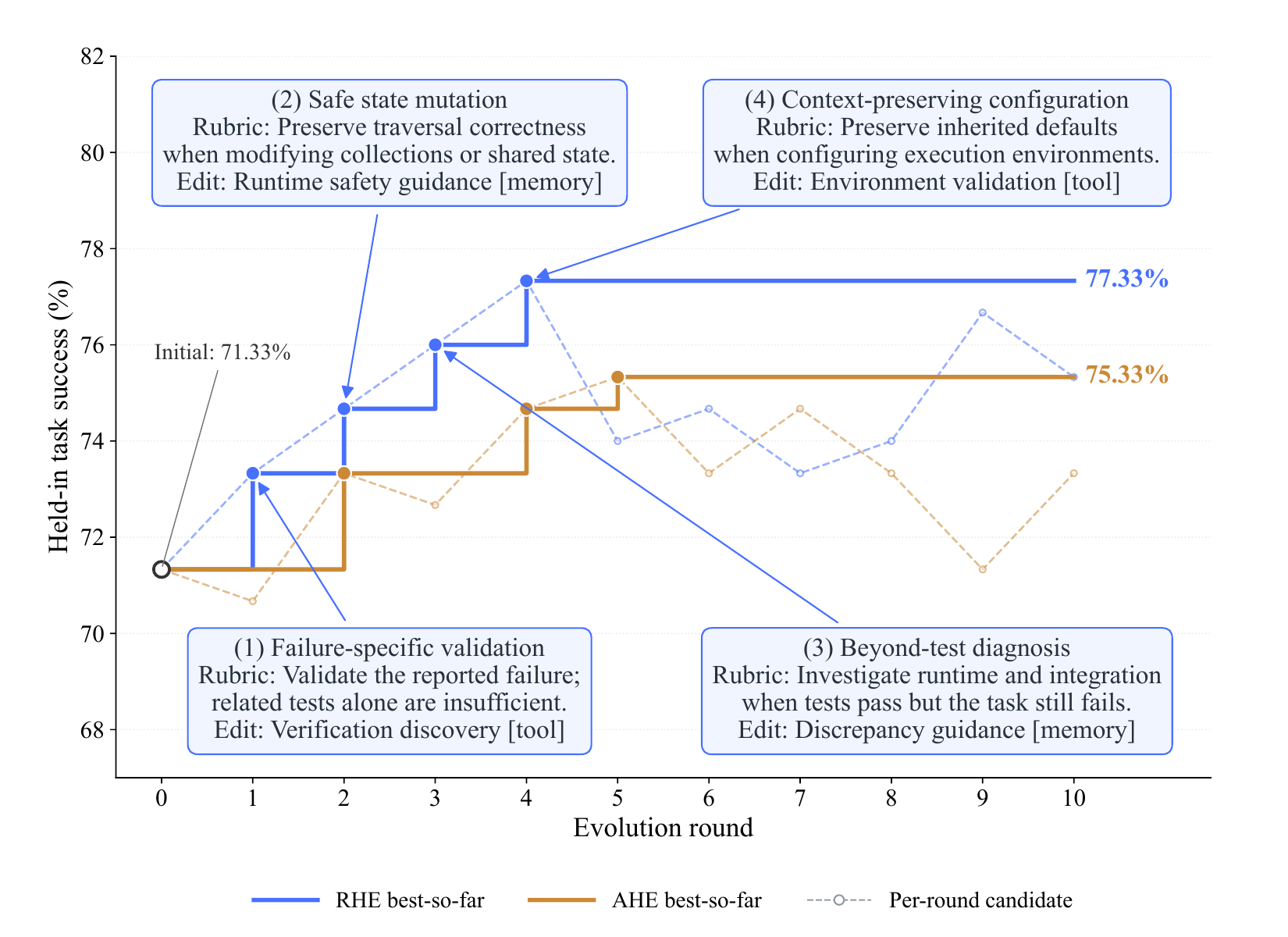}
\caption{\textbf{Harness evolution dynamics.} Held-in task success rates (\%) on SWE-bench
Verified for RHE and AHE under the MiniMax-M2.5 backbone over ten evolution rounds, starting
from the same bash-only harness. Solid lines show best-so-far scores and dashed trajectories
show per-round scores. Annotations (1)--(4) pair behavioral requirements with concrete harness
modifications; brackets indicate the realization categories of selected modifications.}

\label{fig:evolution_curves}
\end{figure}

\paragraph{Evolution Dynamics.}
Figure~\ref{fig:evolution_curves} follows RHE and AHE over ten harness evolution rounds with
MiniMax-M2.5, starting from the shared 71.33\% held-in initial score. RHE reaches 77.33\% at
round 4, while AHE reaches 75.33\% at round 5. Four RHE improvements are annotated with their
behavioral rubrics and corresponding harness realizations. Table~\ref{tab:full_results}
separates per-seed evaluation from across-seed aggregation. Seed 1 reuses the corresponding RHE
evaluations from Table~\ref{tab:harness-evolution}.

\FloatBarrier

Appendix~\ref{app:deployment_cost} reports per-task deployment token usage.
Appendix~\ref{app:supplemental_cost} reports end-to-end optimization cost. Under a shared
2.40B-token optimization cap, RHE achieves 74.95\% held-out success versus 73.05\% for AHE.

\subsection{Ablation Studies}

\paragraph{Effect of Behavioral Abstraction and Experience Reuse.}
Table~\ref{tab:memory_ablation} studies the effects of behavioral abstraction and experience
reuse. RHE achieves the highest held-out (75.17\%) and overall (75.82\%) success, outperforming
trajectory-driven editing and RHE without memory.

\begin{table}[!htbp]
\centering
\caption{\textbf{Ablation of behavioral abstraction and experience reuse.}
Task success rates (\%) under the MiniMax-M2.5 backbone. Evolved rows
show mean $\pm$ SD across three independent runs; the initial row is a fixed, pre-evolution
reference based on repeated evaluations. Trajectory-driven Editing uses trajectory-based
diagnosis and edit refinement without behavioral rubrics.}
\label{tab:memory_ablation}
\small
\setlength{\tabcolsep}{3pt}
\renewcommand{\arraystretch}{1.18}
\begin{tabular*}{\linewidth}{@{\extracolsep{\fill}}lccccc@{}}
\toprule
\textbf{Method} & \shortstack{\textbf{Experience}\\\textbf{reuse}} &
\shortstack{\textbf{Best round}\\\textbf{median [range]}} &
\textbf{Held-in} & \textbf{Held-out} & \textbf{Overall} \\
\midrule
Initial Harness & -- & 0 & \score{71.33}{0.67} & \score{74.00}{0.49} & \score{73.20}{0.40} \\
Trajectory-driven Editing & $\times$ & 7 [6--8] & \score{75.41}{0.64} & \score{73.27}{0.71} & \score{73.91}{0.67} \\
RHE w/o Memory & $\times$ & 6 [5--7] & \score{76.74}{0.46} & \score{74.70}{0.63} & \score{75.31}{0.54} \\
\textbf{RHE} & $\checkmark$ & \textbf{4 [3--5]} & \textbf{\score{77.33}{0.22}} & \textbf{\score{75.17}{0.15}} & \textbf{\score{75.82}{0.04}} \\
\bottomrule
\end{tabular*}
\end{table}

\paragraph{Controlled Comparisons.}
Trajectory-driven editing improves over the initial harness, indicating that execution feedback
can identify useful harness changes. Relative to this baseline, rubric-guided abstraction raises
overall success from 73.91\% to 75.31\%, supporting behavioral rubrics as an intermediate
interface between behavioral diagnosis and harness modification. Adding cross-round experience
reuse further raises overall success to 75.82\% and advances the median held-in best round from
6 to 4 under the same ten-round budget.

\paragraph{Rubric specification and memory organization.}
In a $2\times2$ ablation, adding context and boundaries to rubrics that specify only the desired
behavior raises overall success by 0.82--0.89 percentage points. Hierarchical memory retrieves
relevant rubrics with linked evidence and prior harness realizations, adding 0.95--1.02 points
over flat retrieval of individual records (Appendix~\ref{app:supplemental_factorial}).

\paragraph{Effect of Harness Realization Spaces.}
This ablation varies the permitted realization space among guidance-only, structural-only, and
combined editing while keeping rubric construction, experience reuse, the ten-round evolution
budget, candidate-generation and evaluation budgets, and selection procedure fixed
(Appendix~\ref{app:realization_space}).

\begin{table}[!htbp]
\centering
\caption{\textbf{Ablation of harness realization spaces.}
Task success rates (\%) under the MiniMax-M2.5 backbone are mean $\pm$ SD
across three independent evolution runs.}
\label{tab:realization_analysis}
\small
\setlength{\tabcolsep}{4pt}
\renewcommand{\arraystretch}{1.18}
\begin{tabular*}{\linewidth}{@{\extracolsep{\fill}}lcccc@{}}
\toprule
\textbf{Method} & \shortstack{\textbf{Best round}\\\textbf{median [range]}} &
\textbf{Held-in} & \textbf{Held-out} & \textbf{Overall} \\
\midrule
RHE (Guidance-only) & 6 [5--7] & \score{75.78}{0.59} & \score{73.90}{0.69} & \score{74.47}{0.60} \\
RHE (Structural-only) & 5 [4--6] & \score{76.59}{0.46} & \score{74.60}{0.61} & \score{75.20}{0.55} \\
\textbf{RHE (Combined)} & \textbf{4 [3--5]} & \textbf{\score{77.33}{0.22}} & \textbf{\score{75.17}{0.15}} & \textbf{\score{75.82}{0.04}} \\
\bottomrule
\end{tabular*}
\end{table}

Table~\ref{tab:realization_analysis} shows that combined realization achieves
the highest held-out and overall scores, exceeding guidance-only and
structural-only by 1.35 and 0.62 overall percentage points, respectively.
Under matched evolution and candidate-evaluation budgets, this supports
allowing the same behavioral-rubric interface to guide both structural and
guidance modifications.

\FloatBarrier
\subsection{Analysis}

\subsubsection{Rubric-Guided Harness Modification Analysis}
\label{sec:realization_analysis}
We analyze how behavioral rubrics guide harness modification generation and
how generated edits are subsequently selected.

\begin{figure}[H]
\centering
\includegraphics[width=\linewidth]{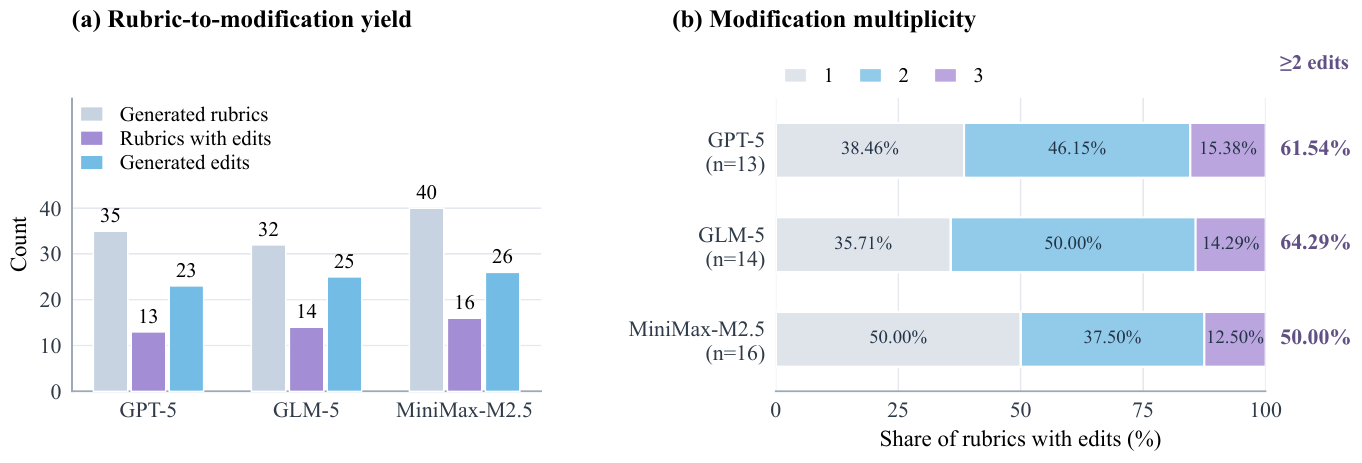}
\caption{\textbf{Rubric-guided harness modification generation.} (a) Counts of generated
rubrics, rubrics yielding at least one concrete edit, and generated edits. (b) Distribution of
one, two, or three edits per rubric yielding an edit; n counts these rubrics, and right-hand
labels give the share yielding at least two edits. Counts include generated edits regardless of
harness selection and do not distinguish component types.}

\label{fig:rubric_realization_statistics}
\end{figure}

\paragraph{(a) Rubric-to-modification yield.}
Figure~\ref{fig:rubric_realization_statistics}(a) shows that 37.14--43.75\% of generated rubrics
lead to at least one concrete harness modification; among them, 1.625--1.786 modifications are
generated per rubric on average. These modifications are further filtered through harness
selection.

\paragraph{(b) One-to-many modification generation.}
Figure~\ref{fig:rubric_realization_statistics}(b) shows that 61.54\%, 64.29\%, and 50.00\% of
rubrics with generated modifications are associated with at least two edits for GPT-5, GLM-5,
and MiniMax-M2.5, respectively. This multiplicity is consistent with a rubric guiding several
concrete edits associated with the same behavioral requirement.
Appendix~\ref{app:rubric_component_mapping} reports generated and retained edits by component,
and Appendix~\ref{app:modification_cases} gives examples of structural and guidance edits.

\paragraph{(c) Behavioral alignment and retrieval.}
With the diagnosis and execution evidence held fixed, independent annotators give higher
alignment scores to harness modifications guided by correctly matched rubrics than to those
in the mismatched and no-rubric controls (Appendix~\ref{app:behavioral_alignment}).
Rubric retrieval achieves Recall@3 of 0.72 against human relevance judgments
(Appendix~\ref{app:retrieval_evaluation}).

\subsubsection{Cross-Environment Transfer}

To investigate whether behavioral rubrics capture transferable behavioral
abstractions, we study transfer from SWE-bench Verified to AppWorld. Of the
40 source rubrics, prespecified human criteria select six, while an independent
MiniMax-M2.5 judge selects eight using a fixed prompt. Both selections are
fixed before inspecting AppWorld held-out results
(Appendix~\ref{app:transfer_protocol}). We transfer only behavioral rubrics,
excluding source task solutions, trajectories, harness edits, and code.

\begin{table}[H]
\centering
\caption{\textbf{Cross-environment transfer of behavioral rubrics from
SWE-bench Verified to \mbox{AppWorld}.} Task success rates (\%) under the
MiniMax-M2.5 backbone. The initial-harness row reports three evaluations
of the fixed harness; evolved-row SDs summarize three independent
evolution runs.}
\label{tab:transfer_results}
\small
\setlength{\tabcolsep}{3pt}
\renewcommand{\arraystretch}{1.18}
\begin{tabular*}{\linewidth}{@{\extracolsep{\fill}}lcccc@{}}
\toprule
\textbf{Method} & \shortstack{\textbf{Imported}\\\textbf{rubrics}} &
\textbf{Held-in} & \textbf{Held-out} & \textbf{Overall} \\
\midrule
Initial harness (pre-evolution) & \textemdash &
$56.67\pm1.11$ & $49.63\pm1.70$ & $53.15\pm0.32$ \\
\midrule
RHE & 0 & $66.79\pm0.21$ & $60.49\pm0.21$ & $63.64\pm0.11$ \\
RHE + All Rubrics & 40 & $64.32\pm0.57$ & $59.26\pm0.64$ & $61.79\pm0.57$ \\
RHE + Human-selected Rubrics & 6 &
$67.28\pm0.43$ & $61.60\pm0.77$ & $64.44\pm0.56$ \\
RHE + LLM-selected Rubrics & 8 & $67.04\pm0.37$ & $61.11\pm0.64$ & $64.07\pm0.49$ \\
\bottomrule
\end{tabular*}
\end{table}

Table~\ref{tab:transfer_results} includes the shared pre-evolution harness
as a reference and compares target-only RHE with AppWorld evolution
initialized from all source rubrics or the human- and LLM-selected subsets.
Human selection raises held-out and overall success to 61.60\% and
64.44\%, versus 60.49\% and 63.64\% for target-only RHE. LLM selection also
yields higher observed success (61.11\% held-out; 64.07\% overall), whereas
importing all 40 rubrics yields 59.26\% held-out and 61.79\% overall. The
LLM-selected condition provides a nonhuman applicability-screening comparison;
together, these results indicate that applicability-aware selection can improve rubric transfer
compared with indiscriminate import.

When the initial AppWorld harness is modified with LLM-selected rubrics and evaluated without
further evolution, held-out success reaches 53.33\%, compared with 49.63\% for the initial
harness, 50.00\% with random rubrics, and 51.11\% with generic guidelines. We also transfer
rubrics from SWE-bench Verified to SWE-Bench Pro (SWE-Pro, \citealp{deng2025swebenchpro})
using disjoint source and target repositories. After ten rounds of evolution on SWE-Pro, held-out
success is 56.25\% with imported rubrics and 55.00\% without them
(Appendix~\ref{app:supplemental_transfer}).

\section{Conclusion}
We introduced behavioral rubric-guided harness evolution, a framework that separates reusable
behavioral specifications from concrete harness realizations. By transforming execution evidence
into behavioral rubrics, RHE guides the generation and selection of harness modifications
through reusable behavioral objectives rather than directly coupling observations with
task-specific edits.

We further introduced hierarchical experience memory that preserves the relationships among
execution evidence, behavioral rubrics, and historical harness realizations, enabling retrieval
and reuse of previously discovered behavioral requirements and realizations across evolution
iterations.

Experiments on SWE-bench Verified and AppWorld demonstrate that RHE consistently improves
harness performance across backbone models and supports applicability-aware cross-environment
transfer of behavioral rubrics. Further analysis shows that behavioral rubrics can guide
multiple concrete realizations across harness components while remaining independent of specific
implementations.

These findings highlight harness evolution as a complementary axis for improving agent
capability, where reusable behavioral abstractions enable continual improvement without
modifying the underlying model.

\section*{Ethics Statement}
The Behavioral Rubric-guided Harness Evolution framework modifies agent prompts, memory, tools,
and middleware. An evolved harness may therefore introduce unintended behavior even when it
improves benchmark success. Our experiments use benchmark task environments and do not establish
safety in production settings. Applications involving sensitive code or data should protect
stored execution evidence and subject generated harness changes to sandboxed evaluation and
human review before deployment.

\section*{Reproducibility Statement}
Appendix~\ref{app:experimental_details} documents the benchmark partitions, initial harnesses,
model request limits, comparison procedures, and evaluation protocol. Appendix~\ref{app:prompts}
provides the prompt templates for rubric construction, harness editing, and transfer selection.
We distinguish repeated evaluations of a frozen harness from independent evolution runs and
specify their aggregation in Appendix~\ref{app:repeatability}; individual full-RHE run results
appear in Appendix~\ref{app:additional_results}. Appendix~\ref{app:additional_analysis}
documents the ablations, transfer controls, and optimization cost comparisons.
Held-out tasks are excluded from method updates and harness selection.

\FloatBarrier
\bibliographystyle{unsrtnat}
\bibliography{references}

\clearpage
\appendix
\addtocontents{toc}{\protect\setcounter{tocdepth}{2}}
\begingroup
\small
\renewcommand{\contentsname}{\normalfont\bfseries Appendix Contents}
\setcounter{tocdepth}{2}
\tableofcontents
\endgroup
\clearpage

\section{Evaluation Variability and Search Robustness}
\label{app:repeatability}

\paragraph{Repeated evaluation of a fixed harness.}
Table~\ref{tab:harness-evolution} evaluates one evolved harness per model, benchmark, and
method. RHE and AHE select their final harnesses using only held-in evolution scores;
ReasoningBank and ACE update their memory or context using the held-in tasks. Each resulting
harness is frozen and evaluated three times on both fixed splits, with fresh task state in each
evaluation. Reported held-in scores do not reuse update-time or selection-time scores. The
initial harness is also fixed and evaluated three times. The statistical unit for these
performance scores is an evaluation repeat, not an independent method update.

\paragraph{Independent evolution runs.}
Tables~\ref{tab:memory_ablation}, \ref{tab:realization_analysis}, and
\ref{tab:transfer_results} summarize three independent evolution runs
per evolved-harness condition. Table~\ref{tab:full_results} provides the
individual full-RHE runs and their across-run summaries for each model and benchmark.
The full-RHE and Combined ablation rows reuse its SWE-bench MiniMax-M2.5 runs;
the ordinary RHE transfer row reuses its AppWorld MiniMax-M2.5 runs.
Seed 1 reuses the same selected
harness and evaluation records as the corresponding RHE row of
Table~\ref{tab:harness-evolution}. Each run starts from the same initial harness but
evolves its own candidates and experience state. Its selected harness is
frozen and evaluated anew on both splits. As in the per-run format in
Table~\ref{tab:full_results}, three repeated evaluations first provide a
mean score for each frozen harness; each evolution run then contributes
one such mean to the across-run summary. The nine evaluations are not
treated as nine independent evolution runs.

\paragraph{Aggregation.}
Let $s_{r,e}^{\mathrm{in}}$ and $s_{r,e}^{\mathrm{out}}$ be the split scores
from evaluation repeat $e\in\{1,2,3\}$ of frozen harness $r$.
For across-evolution summaries, $r$ indexes independent evolution runs;
Table~\ref{tab:harness-evolution} instead reports one evolved harness per
method, model, and benchmark. For each evaluation, compute

\begin{equation}
 s_{r,e}^{\mathrm{all}}
 = w\,s_{r,e}^{\mathrm{in}}+(1-w)\,s_{r,e}^{\mathrm{out}},
 \qquad
 w=\frac{n_{\mathrm{in}}}{n_{\mathrm{in}}+n_{\mathrm{out}}}.
 \label{eq:run_overall_score}
\end{equation}
Here $w=150/500$ for SWE-bench Verified and $w=90/180=1/2$ for AppWorld.
For any score $q\in\{\mathrm{in},\mathrm{out},\mathrm{all}\}$, the
within-harness evaluation mean and sample SD are
\begin{equation}
 m_r^q=\frac{1}{3}\sum_{e=1}^{3}s_{r,e}^q,\qquad
 d_{r,\mathrm{eval}}^q=
 \sqrt{\frac{1}{2}\sum_{e=1}^{3}(s_{r,e}^q-m_r^q)^2}.
 \label{eq:within_harness_statistics}
\end{equation}
Table~\ref{tab:harness-evolution} reports
$m_r^q\pm d_{r,\mathrm{eval}}^q$ for its frozen evolved harnesses.
For the independent-evolution experiments, compute
\begin{equation}
 \bar{m}^q=\frac{1}{3}\sum_{r=1}^{3}m_r^q,\qquad
 d_{\mathrm{evo}}^q=
 \sqrt{\frac{1}{2}\sum_{r=1}^{3}(m_r^q-\bar{m}^q)^2}.
 \label{eq:across_run_statistics}
\end{equation}
The evolved-harness rows of the ablation and transfer tables and the
across-run rows of Table~\ref{tab:full_results} report
$\bar{m}^q\pm d_{\mathrm{evo}}^q$; the individual seed rows report
$m_r^q\pm d_{r,\mathrm{eval}}^q$. Shared full-RHE conditions reuse the
same across-run summaries, which need not equal the fixed-harness results
in Table~\ref{tab:harness-evolution}. Initial-harness scores
summarize repeated evaluations of the fixed initial harness without evolution.

Overall SD is computed from the corresponding overall scores, never by
averaging split SDs. Different split means are not added as a between-split
variance term. Evaluation summaries use unrounded scores, with rounding only for
presentation. The across-run summaries in Table~\ref{tab:full_results} and
their shared full-RHE entries in the controlled tables use unrounded
seed-level means, as specified in its caption.
Entries sharing both the experimental setting and aggregation
level reuse the same records. Matching method names alone do not make a
fixed-harness evaluation summary interchangeable with an across-evolution
summary.

Best round is selected separately within each evolution run using the
earliest held-in maximum during selection. Tables report its median and
range across runs, while Table~\ref{tab:full_results} also provides individual
rounds. Evaluation SD describes execution variability conditional on one
frozen harness. Across-evolution SD describes variability of run-level
performance, including residual evaluation noise; it does not isolate a
pure search-variance component. Neither SD describes variation across individual task outcomes.
Three runs alone do not establish
statistical significance.

\section{Experimental Details}
\label{app:experimental_details}

\subsection{Dataset Partition and Evaluation Protocol}
\label{app:dataset_protocol}

\paragraph{SWE-bench Verified.}
SWE-bench Verified contains 500 repository-level software engineering tasks that require agents
to modify existing repositories and pass the corresponding tests. We partition the benchmark
into 150 held-in tasks for method updates and 350 held-out tasks for final evaluation. The
partition is stratified by repository to approximately preserve the repository distribution
across splits. Behavioral diagnosis, rubric construction, candidate generation, and harness
selection in RHE use only the held-in tasks. The other methods use the same held-in partition
for their update procedures; held-out tasks are reserved for evaluation of each frozen evolved
harness.

\paragraph{AppWorld.}
AppWorld evaluates long-horizon tool use in simulated applications. We use AppWorld version
0.2.0, copied from Git commit \texttt{a072b7a86e7c1d5b1d7175659d750ebb9b79f10a}. Our fixed
180-task evaluation set has 90 held-in tasks (the entire official train partition) and 90
held-out tasks: 27 from \texttt{test\_normal} and 63 from \texttt{test\_challenge}. The sampling
unit is a scenario, not an individual task. We group each test partition by scenario, sort
scenario IDs, and use one \texttt{random.Random(42)} instance to sample 9 of the 56 normal
scenarios, followed by 21 of the 139 challenge scenarios. All three task variants \texttt{\_1},
\texttt{\_2}, and \texttt{\_3} of each selected scenario are included. Selected scenarios and
variants are sorted within each test partition; the held-out sequence places normal tasks before
challenge tasks. This yields a scenario-preserving, approximately proportional sample rather
than 90 independently sampled task IDs. Task identities and split assignments are fixed across
methods and independent runs. Only held-in tasks inform harness evolution, candidate selection,
or experience updates; held-out tasks are reserved for final evaluation of each frozen evolved
harness. Overall success gives the two splits equal weight. The exact scenario manifest is given
below, and the cross-environment transfer procedure is detailed in
Appendix~\ref{app:transfer_protocol}.

\paragraph{AppWorld task manifest.}
Each scenario ID below expands to exactly three task IDs by appending \_1, \_2, and \_3, in that
order. Thus the lists specify all 180 task IDs without repeating each scenario prefix three
times. The held-in list contains 30 scenarios, and the held-out lists contain 9 normal and 21
challenge scenarios.
\begin{quote}
\ttfamily\small
\begin{tabular}{@{}l@{}}
held-in / train:\\
82e2fac 692c77d 2a163ab 6104387 29caf6f afc0fce\\
287e338 27e1026 22cc237 d0b1f43 b7a9ee9 76f2c72\\
34d9492 ce359b5 b0a8eae 229360a 7d7fbf6 e3d6c94\\
ccb4494 60d0b5b 771d8fc 07b42fd 3c13f5a cf6abd2\\
302c169 e7a10f8 c901732 6ea6792 e85d92a aa8502b\\[5pt]
held-out / \texttt{test\_normal}:\\
042a9fc 13547f5 166f4ff 31dc501 325d6ec\\
3aa1a22 b6d1104 d194965 f861c32\\[5pt]
held-out / \texttt{test\_challenge}:\\
099174d 16be9ce 18670a5 1a79e37 3650990 365e0a3\\
3f3c139 6474048 6588a51 77bcb81 80acbaf 81be677\\
8d42650 9aae7da adb1060 af84964 baeb104 d37c235\\
d6d8cb6 dcbd34b f6936d4
\end{tabular}
\end{quote}

\subsection{Model and Harness Configuration}
\label{app:model_configuration}

We evaluate GPT-5, GLM-5, and MiniMax-M2.5 with fixed model parameters. In this paper, the
harness denotes the complete agent execution scaffold, including executable components such as
tools and middleware and agent-facing components such as prompts and deployed memory. Thus,
changes to deployed memory or prompts constitute harness modifications even when executable
components remain fixed. Within each model and benchmark, the four agent-improvement methods
begin from the same single-tool initial harness $H_0$: a shell interface for SWE-bench Verified
and the \texttt{execute\_code} Python interface for AppWorld. The latter adapts the
general-purpose single-tool setup to AppWorld's application environment. The initial harness
provides environment interaction, tool execution, context management, and the task execution
loop. RHE and AHE modify the harness through iterative candidate evolution, whereas
ReasoningBank and ACE adapt its memory or context within the same execution infrastructure.
Model weights, benchmark tasks, execution environments, and evaluation procedures remain fixed.
The initial harness prompts for both environments are reproduced in Appendix~\ref{app:prompts}.

\paragraph{AppWorld task-agent execution profile.}
The AppWorld task-agent and evaluation configuration is summarized below. The model identity
varies by backbone as reported in the main experiments; these settings specify the common
request and task budgets.

\begin{table}[H]
\centering
\caption{\textbf{AppWorld task-agent execution configuration.} Concurrency refers to formal
repeated baseline evaluation, not parallel tool calls within one task.}
\label{tab:appworld_execution}
\small
\setlength{\tabcolsep}{5pt}
\renewcommand{\arraystretch}{1.1}
\begin{tabular}{p{0.70\linewidth}p{0.23\linewidth}}
\toprule
\textbf{Configuration} & \textbf{Value}\\
\midrule
Temperature & 0.7\\
Top-p & 0.95\\
Maximum output tokens per model request & 32,000\\
Configured context length & 128,000\\
Model request timeout & 300 s\\
Streaming & \texttt{false}\\
API type & \texttt{openai\_chat\_\allowbreak completion}\\
Total concurrency for repeated baseline evaluation & 16\\
Model-call budget per task & 50\\
AppWorld interaction budget per task & 50\\
Task time budget & 1,800 s\\
Code-execution timeout & 60 s\\
Evaluator timeout & 120 s\\
AppWorld environment random seed & 42\\
\bottomrule
\end{tabular}
\end{table}

\subsection{Comparison Method Configuration}
\label{app:comparison_methods}

We compare RHE with AHE \citep{lin2026ahe}, ReasoningBank \citep{ouyang2025reasoningbank}, and
ACE \citep{zhang2025ace}. RHE and AHE are iterative harness evolution methods. AHE uses
execution observations and component-level evolution signals to modify system prompts, tools,
middleware, and long-term memory, whereas RHE uses behavioral rubrics to guide modifications.
ReasoningBank and ACE represent experience-based agent improvement: ReasoningBank distills
reasoning strategies from successful and failed trajectories and retrieves them into agent
instructions, while ACE maintains structured context playbooks through generation, reflection,
and curation, including system prompts and online agent memory.

RHE and AHE perform ten rounds of iterative harness evolution under the same round budget and
candidate-evaluation protocol. ReasoningBank and ACE follow their original experience-update
procedures, in which experience is extracted and incorporated before final evaluation. Their
update procedures are not recast as artificial harness evolution rounds, which would change
their original optimization mechanisms. The comparison therefore evaluates different improvement
paradigms under their intended optimization procedures. These four methods share the same
initial harness, backbone model, task partitions, execution environment, and final frozen
evaluation protocol.

\paragraph{Human-designed reference harnesses.}
Figure~\ref{fig:harness_comparison} additionally reports our own SWE-bench Verified evaluations
of OpenCode, Mini-SWE-Agent, and OpenHands with each backbone model. These reference systems use
their respective human-designed scaffolds. Their scores report task success rates as
percentages.

\subsection{Evaluation Metrics}
\label{app:metrics}

The primary metric is task success rate, defined as the percentage of
successfully completed tasks in a fixed benchmark split. On AppWorld, we use
task goal completion (TGC): a task succeeds only when all of its official
evaluation tests pass. Each evolved harness is frozen and evaluated anew
on held-in and held-out tasks. Each evaluation's overall score is computed
using Equation~\ref{eq:run_overall_score}.

\paragraph{Reporting units.}
Table~\ref{tab:harness-evolution} reports three repeated evaluations of each frozen evolved
harness using Equation~\ref{eq:within_harness_statistics}. Evolved-harness rows
in the ablation and transfer tables report across-evolution statistics using
Equation~\ref{eq:across_run_statistics}. Table~\ref{tab:full_results} provides
individual seed evaluations and the corresponding three-seed aggregates.
Seed 1 reuses the corresponding main-text RHE evaluation records.
Appendix~\ref{app:repeatability} distinguishes these two levels.

\paragraph{Deployment-token reporting.}

For each fixed harness and split, token measurements and success scores
come from the same three repeated evaluations used in
Table~\ref{tab:harness-evolution}. Within each evaluation, we average token
consumption over tasks, then report the mean and sample SD of these three
per-evaluation averages. Both axes of Figure~\ref{fig:deployment_cost}
therefore describe repeated evaluation of one fixed harness, not variation
across independently evolved harnesses or token dispersion across tasks.

\subsection{Evolution Budgets and Candidate Evaluation}
\label{app:resource}

For RHE and AHE, each evolution round uses the same task-execution allowance and matched editing
and candidate-evaluation budgets. Execution trajectories provide evidence for proposing harness
modifications. RHE allocates one structural and one guidance candidate from the same parent and
frozen rubric state. If the edits are complementary and mechanically compatible, the integrator
constructs one additional combined candidate. Each valid proposed candidate is evaluated once on
the held-in set; the selected candidate becomes the parent for the next round. If none improves
the held-in score, the current harness is retained. Both methods complete ten rounds and return
their final harnesses. The complementarity prompt is reproduced in Appendix~\ref{app:prompts}.

\paragraph{RHE model-role limits.}
Table~\ref{tab:model_role_limits} specifies the request limits for each RHE role. The task-agent
row applies to SWE-bench Verified; AppWorld uses the separate task-agent profile in
Table~\ref{tab:appworld_execution}. The analysis and editor rows apply to both benchmarks. An
unset top-p means that no value was explicitly supplied for that request, rather than that top-p
was zero.

\begin{table}[H]
\centering
\caption{\textbf{RHE model-role configuration and per-candidate limits.} Editor limits apply
separately to structural, guidance, and optional complementary candidates.}
\label{tab:model_role_limits}
\small
\setlength{\tabcolsep}{3pt}
\renewcommand{\arraystretch}{1.15}
\begin{tabular}{@{}p{0.28\linewidth}p{0.06\linewidth}p{0.06\linewidth}p{0.14\linewidth}p{0.14\linewidth}p{0.20\linewidth}@{}}
\toprule
\textbf{Role} & \textbf{Temp.} & \textbf{Top-p} & \textbf{Max. output} & \textbf{Context} & \textbf{Call limit}\\
\midrule
Task agent (SWE-bench) & 0.7 & 0.95 & 32,000 tokens & 200,000 tokens & 300 turns per task\\
Analysis (trajectory diagnosis and rubric synthesis) & 0.2 & unset & 12,288 tokens & 131,072 tokens & 4 model requests per analysis\\
Structural, guidance, or complementarity editor & 0.2 & unset & 16,384 tokens & 200,000 tokens & 48 model requests and 96 tool calls per candidate\\
\bottomrule
\end{tabular}
\end{table}
For SWE-bench Verified, one shell command has a 300-second timeout. An editor model request has
a 300-second timeout, and the editing process for one candidate has a 3,600-second time limit.
The complementary candidate is generated only when the integrator finds a valid composition of
the two standalone edits; the round therefore evaluates at most three new candidates.

ReasoningBank and ACE instead follow their respective memory or context update procedures on the
held-in tasks. They do not use a ten-round harness evolution budget. The comparison therefore
shares the initial harness, task partitions, and frozen final evaluation protocol without
equating their update procedures.

\section{Additional Experimental Results}
\label{app:additional_results}

\subsection{Per-Run Evaluation Results}

Table~\ref{tab:full_results} separates within-harness evaluation variability
from variability across independent evolution runs. Seed 1 in each block
reuses the selected RHE harness and repeated-evaluation results reported in
Table~\ref{tab:harness-evolution}. The remaining seeds describe separately
evolved harnesses. Across-run statistics summarize all three seed-level
means. Shared full-RHE conditions in the ablation and transfer tables reuse
these aggregates; they need not match the fixed-harness Table~\ref{tab:harness-evolution} results. Overall
means use task-count weights of 30\%/70\% for SWE-bench Verified and
50\%/50\% for AppWorld.

\begin{table}[H]
\centering
\caption{\textbf{Full RHE across independent evolution seeds.}
Seed rows report mean $\pm$ evaluation SD. $^{\ast}$Seed 1 reuses the
corresponding RHE results in Table~\ref{tab:harness-evolution}.
Across-run rows report mean $\pm$ sample SD across evolution runs;
best round is summarized as median [range]. Scores are success rates (\%),
with task-weighted Overall means. All across-run aggregates are computed
from the three unrounded seed-level success rates and are distinct from the fixed-harness
statistics in Table~\ref{tab:harness-evolution}. Because seed means are displayed
to two decimals, averaging the printed seed means can differ from an across-run
mean by 0.01 percentage points (e.g., AppWorld GLM-5 held-out).
Shared full-RHE conditions
in the ablation and transfer tables reuse these across-run aggregates.}
\label{tab:full_results}
\small
\setlength{\tabcolsep}{3pt}
\renewcommand{\arraystretch}{1.16}
\begin{tabular*}{\linewidth}{@{\extracolsep{\fill}}llcccc@{}}
\toprule
\textbf{Model} & \shortstack{\textbf{Evolution}\\\textbf{seed}} &
\shortstack{\textbf{Best}\\\textbf{round}} &
\textbf{Held-in} & \textbf{Held-out} & \textbf{Overall} \\
\midrule
\rowcolor{swecolor}
\multicolumn{6}{c}{\textbf{SWE-bench Verified}} \\
\multirow{5}{*}{GLM-5} & Seed 1$^{\ast}$ & 4 & \score{76.89}{0.38} & \score{76.67}{1.08} & \score{76.73}{0.64} \\
 & Seed 2 & 6 & \score{76.67}{0.67} & \score{76.67}{0.92} & \score{76.67}{0.70} \\
 & Seed 3 & 5 & \score{76.89}{0.38} & \score{76.29}{1.03} & \score{76.47}{0.83} \\
 & \shortstack[l]{\textbf{Across-run}\\\textbf{statistics}} & \textbf{5 [4--6]} & \textbf{\score{76.81}{0.13}} & \textbf{\score{76.54}{0.22}} & \textbf{\score{76.62}{0.14}} \\
\addlinespace[4pt]
\multirow{5}{*}{GPT-5} & Seed 1$^{\ast}$ & 6 & \score{69.11}{1.02} & \score{68.48}{0.92} & \score{68.67}{0.95} \\
 & Seed 2 & 5 & \score{69.33}{0.67} & \score{68.67}{1.00} & \score{68.87}{0.90} \\
 & Seed 3 & 5 & \score{68.89}{0.77} & \score{68.86}{1.03} & \score{68.87}{0.95} \\
 & \shortstack[l]{\textbf{Across-run}\\\textbf{statistics}} & \textbf{5 [5--6]} & \textbf{\score{69.11}{0.22}} & \textbf{\score{68.67}{0.19}} & \textbf{\score{68.80}{0.12}} \\
\addlinespace[4pt]
\multirow{5}{*}{MiniMax-M2.5} & Seed 1$^{\ast}$ & 4 & \score{77.33}{0.67} & \score{75.14}{0.57} & \score{75.80}{0.53} \\
 & Seed 2 & 3 & \score{77.11}{0.38} & \score{75.33}{0.72} & \score{75.87}{0.61} \\
 & Seed 3 & 5 & \score{77.56}{0.38} & \score{75.05}{0.59} & \score{75.80}{0.53} \\
 & \shortstack[l]{\textbf{Across-run}\\\textbf{statistics}} & \textbf{4 [3--5]} & \textbf{\score{77.33}{0.22}} & \textbf{\score{75.17}{0.15}} & \textbf{\score{75.82}{0.04}} \\
\bottomrule
\end{tabular*}
\end{table}

\begin{table}[H]
\ContinuedFloat
\centering
\caption[]{\textbf{Full RHE across independent evolution seeds (continued).}
AppWorld results, with the same reporting conventions as above.}
\small
\setlength{\tabcolsep}{3pt}
\renewcommand{\arraystretch}{1.16}
\begin{tabular*}{\linewidth}{@{\extracolsep{\fill}}llcccc@{}}
\toprule
\textbf{Model} & \shortstack{\textbf{Evolution}\\\textbf{seed}} &
\shortstack{\textbf{Best}\\\textbf{round}} &
\textbf{Held-in} & \textbf{Held-out} & \textbf{Overall} \\
\midrule
\rowcolor{appcolor}
\multicolumn{6}{c}{\textbf{AppWorld}} \\
\multirow{5}{*}{GLM-5} & Seed 1$^{\ast}$ & 3 & \score{91.85}{1.70} & \score{92.59}{0.64} & \score{92.22}{0.56} \\
 & Seed 2 & 4 & \score{93.33}{1.11} & \score{92.59}{0.64} & \score{92.96}{0.64} \\
 & Seed 3 & 4 & \score{93.70}{0.64} & \score{92.96}{0.64} & \score{93.33}{0.56} \\
 & \shortstack[l]{\textbf{Across-run}\\\textbf{statistics}} & \textbf{4 [3--4]} & \textbf{\score{92.96}{0.98}} & \textbf{\score{92.72}{0.21}} & \textbf{\score{92.84}{0.57}} \\
\addlinespace[4pt]
\multirow{5}{*}{GPT-5} & Seed 1$^{\ast}$ & 4 & \score{93.70}{1.28} & \score{93.33}{1.11} & \score{93.52}{1.16} \\
 & Seed 2 & 5 & \score{93.70}{0.64} & \score{93.33}{0.00} & \score{93.52}{0.32} \\
 & Seed 3 & 5 & \score{93.70}{0.64} & \score{93.70}{0.64} & \score{93.70}{0.32} \\
 & \shortstack[l]{\textbf{Across-run}\\\textbf{statistics}} & \textbf{5 [4--5]} & \textbf{\score{93.70}{0.00}} & \textbf{\score{93.46}{0.21}} & \textbf{\score{93.58}{0.11}} \\
\addlinespace[4pt]
\multirow{5}{*}{MiniMax-M2.5} & Seed 1$^{\ast}$ & 7 & \score{66.67}{1.11} & \score{60.37}{1.28} & \score{63.52}{1.16} \\
 & Seed 2 & 6 & \score{66.67}{1.11} & \score{60.74}{0.64} & \score{63.70}{0.64} \\
 & Seed 3 & 5 & \score{67.04}{0.64} & \score{60.37}{0.64} & \score{63.70}{0.64} \\
 & \shortstack[l]{\textbf{Across-run}\\\textbf{statistics}} & \textbf{6 [5--7]} & \textbf{\score{66.79}{0.21}} & \textbf{\score{60.49}{0.21}} & \textbf{\score{63.64}{0.11}} \\
\bottomrule
\end{tabular*}
\end{table}

\FloatBarrier
\subsection{Retention of Earlier Behaviors}
\label{app:supplemental_retention}

We track the four capabilities annotated in Figure~\ref{fig:evolution_curves}. Once each capability
is acquired, we apply its corresponding behavioral probe to later snapshots of the evolving
harness. Table~\ref{tab:longitudinal_retention} summarizes the 30 probe checks across the four
tracked capabilities in the ten-round trajectory. The observed retention pertains to these
tested capabilities and snapshots.

\begin{table}[!htbp]
\centering
\caption{\textbf{Capability retention across later harness snapshots.}}
\label{tab:longitudinal_retention}
\small
\begin{tabular*}{\linewidth}{@{\extracolsep{\fill}}lrrr@{}}
\toprule
\textbf{Capability} & \textbf{Acquired round} & \textbf{Snapshots tested} & \textbf{Retained} \\
\midrule
Failure-specific validation & 1 & 9 & 9/9 \\
Safe state mutation & 2 & 8 & 8/8 \\
Beyond-test diagnosis & 3 & 7 & 7/7 \\
Context-preserving configuration & 4 & 6 & 6/6 \\
Total & \textemdash & 30 & 30/30 \\
\bottomrule
\end{tabular*}
\end{table}

\FloatBarrier
\section{Additional Analysis}
\label{app:additional_analysis}

\subsection{Evolution Interface and Experience Reuse Ablations}
\label{app:memory_ablation}

Table~\ref{tab:memory_ablation} compares the initial harness,
trajectory-driven editing, RHE without memory, and full RHE on MiniMax-M2.5,
measuring best-round timing and selected-harness performance.
All conditions use the same SWE-bench evolution and held-out task sets
specified in Appendix~\ref{app:dataset_protocol}.

\paragraph{Full RHE.}
Each iteration evaluates the selected parent on the evolution tasks, constructs
or updates rubrics, retrieves permitted experience, proposes bounded harness
changes, and evaluates candidates. The shared selection rule determines the
next parent. Evidence, rubrics, edits, and outcomes persist with their links.

\paragraph{Trajectory-driven Editing.}
The editor analyzes current-parent execution trajectories and their observed task outcomes to
diagnose behavioral deficiencies. It proposes harness modifications from this diagnosis and can
reflect on the same evidence to revise a proposal, with at most three self-refinement retries.
These retries remain within the assigned proposal slot; only its final proposal enters the
common candidate-evaluation and selection procedure. The condition constructs no behavioral
rubrics and retrieves no prior evolution experience. Its harness editing space, two standalone
proposal slots, optional combined slot, held-in task-evaluation allowance, and selection
procedure match RHE w/o Memory. The model configuration and per-call editing limits also match
those of rubric-guided editing. These shared limits do not imply equal numbers of analysis calls
or equal realized token use. Removed rubric and retrieval calls do not purchase additional
candidates or task evaluations. This comparison tests the effect of explicitly organizing the
trajectory diagnosis as a behavioral rubric when cross-round experience reuse is disabled.

\paragraph{RHE w/o Memory.}
At each iteration, we started the evolution agent with a fresh conversation and an empty
experience store. Rubric construction and within-iteration revision used current-parent
evidence; previous evidence, rubrics, edits, outcomes, summaries, and history-search tools were
unavailable. At the iteration boundary, we retained only the selected harness, including its
learned instructions and deployed task-agent memory, and the evaluator state required by the
common selection rule. Audit logs remained outside the accessible workspace of the evolution
agent. We preserved ordinary task-agent context within each task. This ablation therefore tests
explicit cross-round experience reuse while retaining learned changes within the selected
harness.

The evolved conditions are run independently from the same initial harness, rather than applied
sequentially. Their matched execution and reporting protocol is detailed in
Appendix~\ref{app:controlled_reporting}. The median earliest held-in peak occurs at round 7
[6--8] for trajectory-driven editing, round 6 [5--7] for RHE without memory, and round 4 [3--5]
for full RHE. All conditions complete ten rounds; best round marks the earliest held-in peak,
not a stopping time.

\subsubsection{Rubric Specification and Memory Organization}
\label{app:supplemental_factorial}

We vary rubric specification and memory organization on SWE-bench Verified with MiniMax-M2.5.
The simplified rubric retains the desired behavior. The full rubric also specifies the applicable
context and boundary constraints. Both variants have access to the same diagnoses and execution
evidence. For a given rubric variant, both memory layouts index the same historical record pool:
execution evidence, rubrics, and historical harness realizations with their evaluation outcomes.
Flat memory searches these records independently by semantic similarity. Hierarchical memory
retrieves relevant rubrics and follows their links to evidence and prior realizations
(Appendix~\ref{app:memory}). Both layouts use the same encoder and retrieval token limit.

All four conditions share the initial harness, task splits, ten-round budget, candidate generation
and evaluation procedure, editor-call limits, and context ceiling. Table~\ref{tab:factorial_rubric_memory}
reports means and sample SDs across three independent evolution runs under the aggregation in
Appendix~\ref{app:repeatability}. The full rubric scores higher with either memory layout.
Hierarchical memory also scores higher with either rubric variant.

\begin{table}[!htbp]
\centering
\caption{\textbf{Factorial ablation of rubric specification and memory organization.}
SWE-bench Verified success rates (\%) with MiniMax-M2.5, reported as mean $\pm$ sample SD
across three independent evolution runs.}
\label{tab:factorial_rubric_memory}
\small
\begin{tabular*}{\linewidth}{@{\extracolsep{\fill}}lllrrr@{}}
\toprule
\textbf{Condition} & \textbf{Rubric} & \textbf{Memory} & \textbf{Held-in} & \textbf{Held-out} & \textbf{Overall} \\
\midrule
A & Simplified & Flat & \score{75.33}{0.44} & \score{73.40}{0.55} & \score{73.98}{0.50} \\
B & Full & Flat & \score{76.15}{0.34} & \score{74.32}{0.45} & \score{74.87}{0.42} \\
C & Simplified & Hierarchical & \score{76.30}{0.34} & \score{74.44}{0.43} & \score{75.00}{0.40} \\
D & Full & Hierarchical & \textbf{\score{77.33}{0.22}} & \textbf{\score{75.17}{0.15}} & \textbf{\score{75.82}{0.04}} \\
\bottomrule
\end{tabular*}
\end{table}

Table~\ref{tab:factorial_edit_counts} reports edit counts and peak timing. Accepted edits are
unique modifications retained through harness selection. The full system retains 7 of 26
generated edits, compared with 4 of 34 for simplified rubrics with flat memory.
All conditions complete ten rounds. Peak round refers to the earliest held-in maximum.

\begin{table}[!htbp]
\centering
\caption{\textbf{Edit effectiveness and peak timing for conditions A--D.}
Validity is valid/generated, acceptance is accepted/valid, and yield is accepted/generated.
Peak round is reported as median [range].}
\label{tab:factorial_edit_counts}
\small
\setlength{\tabcolsep}{2pt}
\begin{tabular*}{\linewidth}{@{\extracolsep{\fill}}lrrrrrrr@{}}
\toprule
\textbf{Condition} & \textbf{Generated} & \textbf{Valid} & \textbf{Accepted} &
\textbf{Validity} & \textbf{Acceptance} & \textbf{Yield} & \textbf{Peak round} \\
\midrule
A & 34 & 19 & 4 & 55.9\% & 21.1\% & 11.8\% & 6 [5--7] \\
B & 30 & 20 & 5 & 66.7\% & 25.0\% & 16.7\% & 6 [5--7] \\
C & 30 & 21 & 6 & 70.0\% & 28.6\% & 20.0\% & 5 [4--6] \\
D & 26 & 19 & 7 & 73.1\% & 36.8\% & 26.9\% & 4 [3--5] \\
\bottomrule
\end{tabular*}
\end{table}

To examine which historical records aid editing, we compare three settings with the same
initial harness, backbone, tasks, ten-round budget, and candidate generation and evaluation
procedure. With no experience reuse, 4 of 20 valid edits are accepted (20.0\%, 34 generated).
With retrieved rubrics alone, 6 of 21 are accepted (28.6\%, 30 generated).
With the full hierarchical memory, which also provides linked evidence and prior realizations,
7 of 19 are accepted (36.8\%, 26 generated).

\FloatBarrier

\subsection{Controlled Cross-Environment Transfer}
\label{app:transfer_protocol}

Table~\ref{tab:transfer_results} includes the shared pre-evolution harness
as a reference alongside the MiniMax-M2.5 comparison of target-only RHE,
initialization with all source rubrics, and initialization with rubrics
selected by a human or an LLM judge. The primary contrast tests whether
applicability-based selection improves transfer relative to importing the
full source bank.

\paragraph{Source bank construction.}
Ten SWE-bench Verified evolution rounds produced 40 source rubrics.
Using prespecified AppWorld applicability criteria, we manually selected six.
An independent MiniMax-M2.5 judge, using the same backbone as the AppWorld
agent, selected eight from the same 40 rubrics with a fixed applicability prompt
(Appendix~\ref{app:prompts}). The full-bank condition imports
all 40; the six human-selected rubric specifications are listed in
Appendix~\ref{app:transferable_rubrics}. Source task solutions, traces,
realized edits, and harness code are not transferred as rubric content. Both
selectors fixed their decisions before any AppWorld held-out results were
inspected.

\paragraph{Target configurations.}
All settings start from the same AppWorld harness with the same supported tool
interface and an empty target-experience store. They follow the same target
evolution procedure and differ only in the source rubrics loaded at
initialization. RHE starts with no source rubrics and constructs them from
target-environment trajectories; the other settings import all 40, the six
human-selected rubrics, or the eight LLM-selected rubrics. Imported rubrics
initialize the target rubric bank, not the executable harness. During AppWorld
evolution, target evidence can confirm, revise, or deactivate imported rubrics
before they guide edits. Table~\ref{tab:transfer_screening_counts} reports
the associated rubric and modification counts.

\begin{table}[H]
\centering
\caption{\textbf{Applicability-based source-rubric selection and successful harness
modifications in AppWorld.} Counts come from one prespecified run per condition using the same
seed.}

\label{tab:transfer_screening_counts}
\small
\setlength{\tabcolsep}{3pt}
\renewcommand{\arraystretch}{1.18}
\begin{tabular*}{\linewidth}{@{\extracolsep{\fill}}lrrrr@{}}
\toprule
\textbf{Selector} & \shortstack{\textbf{Selected}\\\textbf{rubrics}} &
\shortstack{\textbf{Rubrics yielding}\\\textbf{successful modifications}} &
\shortstack{\textbf{Successful}\\\textbf{modifications}} &
\shortstack{\textbf{Modification}\\\textbf{yield}} \\
\midrule
Human screening & 6 & 3 & 5 & 83.3\% \\
LLM judge & 8 & 4 & 6 & 75.0\% \\
All rubrics & 40 & 8 & 9 & 22.5\% \\
\bottomrule
\end{tabular*}
\end{table}

Modification yield is $N_{\mathrm{successful\ modifications}}/N_{\mathrm{selected\ rubrics}}$.
It counts modifications rather than distinct rubrics and is not a probability of transfer.
Table~\ref{tab:transfer_results} reports success-rate summaries across three independent runs.
A larger selected bank can yield more successful modifications in the recorded run while reducing
mean final held-out success, as in the all-rubrics condition.

\paragraph{Applicability-based rubric selection quality.}
Three computer science PhD annotators assessed the source rubrics. They
scored each rubric on four dimensions from 1 to 5, where higher scores
indicate stronger properties of a transferable behavioral specification.
Table~\ref{tab:transfer_selection_quality} reports human ratings of the
40 source rubrics and the human- and LLM-selected subsets under the same
four-criterion evaluation. The MiniMax-M2.5 judge is used to select rubrics
for transfer, but its scores are not used in this quality comparison.
Both selected subsets have higher mean human ratings than the full source
bank on each criterion. These ratings are descriptive; target-task success
is reported separately in Table~\ref{tab:transfer_results}.

\begin{table}[H]
\centering
\caption{\textbf{Applicability-based rubric selection quality.}
All three sets use the same human evaluation on four 1--5 criteria;
Overall averages the four criterion means.}
\label{tab:transfer_selection_quality}
\footnotesize
\setlength{\tabcolsep}{2pt}
\renewcommand{\arraystretch}{1.18}
\begin{tabular*}{\linewidth}{@{\extracolsep{\fill}}lrrrrrr@{}}
\toprule
\textbf{Selection} & \shortstack{\textbf{No.}\\\textbf{rubrics}} &
\shortstack{\textbf{Behavioral}\\\textbf{abstraction}} &
\shortstack{\textbf{Target}\\\textbf{applicability}} &
\shortstack{\textbf{Implementation}\\\textbf{independence}} &
\textbf{Actionability} & \textbf{Overall} \\
\midrule
All rubrics & 40 & 3.13 & 2.95 & 3.08 & 3.01 & 3.04 \\
Human-selected & 6 & 4.17 & 4.28 & 4.11 & 4.00 & 4.14 \\
LLM-selected & 8 & 4.00 & 4.17 & 4.04 & 4.00 & 4.05 \\
\bottomrule
\end{tabular*}
\end{table}

Table~\ref{tab:rubric_annotation_agreement} reports ordinal Krippendorff's $\alpha$ for these
ratings, with a macro average of 0.71.

\begin{table}[!htbp]
\centering
\caption{\textbf{Inter-annotator agreement for rubric quality.} Confidence intervals are
bootstrap 95\% intervals.}
\label{tab:rubric_annotation_agreement}
\small
\begin{tabular*}{\linewidth}{@{\extracolsep{\fill}}lrr@{}}
\toprule
\textbf{Criterion} & \textbf{Ordinal $\alpha$} & \textbf{95\% CI} \\
\midrule
Behavioral abstraction & 0.74 & [0.61, 0.84] \\
Target applicability & 0.65 & [0.49, 0.78] \\
Implementation independence & 0.77 & [0.65, 0.86] \\
Actionability & 0.69 & [0.54, 0.81] \\
Macro average & 0.71 & \textemdash \\
\bottomrule
\end{tabular*}
\end{table}

\FloatBarrier

\paragraph{Human transfer-rating instructions.}
The annotators applied the following anchors to each dimension:
\begin{description}[leftmargin=0pt,labelsep=0pt,style=nextline]
\item[Behavioral abstraction: Does the rubric describe a reusable behavioral
requirement rather than a source-specific fix?]
\textbf{1:} It describes a specific task, repository, bug, tool, or workflow
and cannot be used outside the source context.
\textbf{2:} It relies mainly on source-specific details, with little
transferable behavior.
\textbf{3:} It captures some abstract behavior but still requires the source
context for interpretation.
\textbf{4:} It mainly describes reusable behavior, with only minor contextual
information.
\textbf{5:} It expresses an agent behavior reusable across tasks.

\item[Target applicability: Is the rubric relevant and useful for the target
environment?]
\textbf{1:} No corresponding behavioral need exists in the target environment.
\textbf{2:} Only weakly related situations exist, with limited practical value.
\textbf{3:} Similar situations exist, but the benefit is uncertain.
\textbf{4:} Clearly corresponding situations exist, and applying the rubric
is likely to be useful.
\textbf{5:} The behavioral need is widespread in the target environment, and
the rubric clearly applies.

\item[Implementation independence: Does the rubric specify what the agent
should do rather than how?]
\textbf{1:} It is tied to a specific tool, API, repository, or workflow.
\textbf{2:} It depends heavily on a particular implementation.
\textbf{3:} It includes implementation details that can be abstracted away.
\textbf{4:} It is largely independent of implementation, apart from necessary
context.
\textbf{5:} It specifies a behavioral objective realizable through different
harness designs.

\item[Harness evolution actionability: Can the rubric guide concrete harness
improvements?]
\textbf{1:} It is too vague to guide a modification.
\textbf{2:} It gives a general direction that is difficult to turn into an edit.
\textbf{3:} A potential modification direction can be inferred.
\textbf{4:} It clearly guides changes to prompts, tools, memory, or other
harness components.
\textbf{5:} It states an actionable behavioral objective that directly guides
harness evolution.
\end{description}
For a rated rubric, the overall score is
$(\mathrm{BA}+\mathrm{TA}+\mathrm{II}+\mathrm{HA})/4$.

\paragraph{Human--LLM selection agreement.}
The human and LLM selectors share five rubrics. Relative to the human-selected
set, LLM selection has overlap precision $5/8=62.5\%$ and overlap recall
$5/6=83.3\%$; the Jaccard similarity is $5/(6+8-5)=55.6\%$.
These values measure agreement between selectors, not whether a rubric
improves AppWorld performance.

\begin{table}[H]
\centering
\caption{\textbf{Agreement between human and LLM source-rubric selection.}
Precision and recall use the human-selected set as a reference, not as a
ground-truth label of transferability.}
\label{tab:transfer_selection_agreement}
\small
\setlength{\tabcolsep}{6pt}
\renewcommand{\arraystretch}{1.18}
\begin{tabular*}{\linewidth}{@{\extracolsep{\fill}}lr@{}}
\toprule
\textbf{Measure} & \textbf{Value} \\
\midrule
Human-selected rubrics & 6 \\
LLM-selected rubrics & 8 \\
Shared rubrics & 5 \\
LLM overlap precision & 62.5\% \\
LLM overlap recall & 83.3\% \\
Jaccard similarity & 55.6\% \\
\bottomrule
\end{tabular*}
\end{table}

\paragraph{Target data and leakage controls.}
Disjoint AppWorld evolution and held-out task manifests are fixed before source adaptation. Task
state is reset for each candidate execution, and held-out artifacts are excluded from evolution
workspaces. Only target evolution results inform retrieval tuning, rubric revision, candidate
selection, or stopping. Final harnesses are frozen before held-out evaluation.

\paragraph{Budgets and transfer measurements.}
The evolved AppWorld configurations in Table~\ref{tab:transfer_results} use the same
initial harness and ten-round budget, with three independent evolution runs per condition.
Held-in tasks guide evolution and harness selection; held-out tasks do not
participate in selection. Table scores come from a new evaluation of each
frozen selected harness on both splits; the held-in selection scores are not
reused as reported evaluation scores.

Evolved-harness success rates in Table~\ref{tab:transfer_results} report
means and sample SDs across three independent evolution runs per method.
Each run contributes its final harness's mean over three evaluations.
Overall is task-count-weighted within each evaluation before averaging
within runs and aggregating across runs; split SDs are not averaged.
The ordinary RHE row reuses the AppWorld MiniMax-M2.5 across-run summary
from Table~\ref{tab:full_results}. Evolved-harness performance SD describes
across-run variability, including residual evaluation noise.

\FloatBarrier
\subsubsection{AppWorld Controls and Transfer to SWE-Bench Pro}
\label{app:supplemental_transfer}

\paragraph{Transfer to AppWorld.}
We compare the human- and LLM-selected subsets described above with eight rubrics drawn at
random from the 40 source rubrics and eight general behavioral
guidelines written independently of failures on SWE-bench Verified. Each condition starts from
the same AppWorld harness and uses the same editor. In the setting without further evolution,
we use the imported guidance to generate modifications to the initial harness. We then freeze
the modified harness and evaluate it on the held-out tasks. Feedback from this evaluation is
kept out of editing and candidate selection. The initial harness serves as the reference in
this setting when no guidance is imported. The second setting completes ten rounds of target
evolution.

\begin{table}[!htbp]
\centering
\caption{\textbf{AppWorld rubric transfer with random and generic controls.}
Values are mean held-out success rates (\%). Table~\ref{tab:transfer_results} reports
uncertainty for the original initial-harness and ten-round comparisons.}
\label{tab:appworld_transfer_controls}
\small
\begin{tabular*}{\linewidth}{@{\extracolsep{\fill}}lrrr@{}}
\toprule
\textbf{Imported guidance} & \textbf{Count} &
\textbf{Without further evolution} & \textbf{After ten rounds} \\
\midrule
None & 0 & 49.63 & 60.49 \\
Random source rubrics & 8 & 50.00 & 59.75 \\
Generic guidelines & 8 & 51.11 & 60.00 \\
LLM-selected rubrics & 8 & 53.33 & 61.11 \\
Human-selected rubrics & 6 & 53.33 & 61.60 \\
All source rubrics & 40 & \textemdash & 59.26 \\
\bottomrule
\end{tabular*}
\end{table}

The LLM-selected subset achieves higher held-out success than the random and generic controls
in both settings (Table~\ref{tab:appworld_transfer_controls}). In the setting without further
evolution, five of its eight rubrics yield successful realizations. After ten rounds, initializing
with all 40 rubrics yields lower success than starting with no imported guidance, consistent with
the value of applicability screening.

\paragraph{Transfer to SWE-Pro.}
We also transfer rubrics from SWE-bench Verified to SWE-Pro. The 12 source repositories are disjoint from
the 11 target repositories used for this comparison. Within SWE-Pro, 40 evolution tasks and
80 held-out tasks are distinct instances from the same target repository pool. Both conditions
use MiniMax-M2.5 and the same initial harness and ten-round evolution budget. One starts with
an empty rubric memory and the other with rubrics imported from SWE-bench Verified. Thus
Table~\ref{tab:swepro_transfer} measures the benefit of initializing target evolution
with source rubrics.

\begin{table}[!htbp]
\centering
\caption{\textbf{Cross-benchmark rubric transfer to SWE-Pro.}
Success rates (\%) before and after target evolution. Overall success is weighted by task count.}
\label{tab:swepro_transfer}
\small
\begin{tabular*}{\linewidth}{@{\extracolsep{\fill}}lrr@{}}
\toprule
\textbf{Metric} & \textbf{Without imported rubrics} & \textbf{With imported rubrics} \\
\midrule
Initial held-in & 47.50 & 47.50 \\
Initial held-out & 48.75 & 48.75 \\
Final held-in & 60.00 & 62.50 \\
Final held-out & 55.00 & 56.25 \\
Final overall & 56.67 & 58.33 \\
\bottomrule
\end{tabular*}
\end{table}

\FloatBarrier

\subsection{Human-Selected Source Rubrics for AppWorld}
\label{app:transferable_rubrics}

The six rubrics below were manually screened from the 40-rubric SWE-bench
source bank for AppWorld applicability. Inclusion means that a behavioral
requirement could apply in AppWorld; it does not imply that the rubric was
used to modify the harness. Three of the six led to five successful edits.

\begin{rubricbox}{1. Verify the requested outcome in observable application state.}
\par\noindent\textbf{Behavior.} Read the relevant application state and compare it with the
user's requested outcome before reporting completion.
\par\noindent\textbf{Context.} After an action intended to change application state, when
a relevant read operation is available.
\par\noindent\textbf{Boundary.} A successful API response alone does not establish task
completion. Do not repeat a state-changing action merely to verify it. If
the outcome cannot be observed, report it as unverified.
\end{rubricbox}

\begin{rubricbox}{2. Verify every explicit user requirement and constraint.}
\par\noindent\textbf{Behavior.} Check that each explicit requirement has been satisfied and
each constraint has been respected.
\par\noindent\textbf{Context.} Tasks with multiple requested actions, conditions, or
constraints.
\par\noindent\textbf{Boundary.} Do not invent additional requirements or expand the task.
Report partial completion accurately when some requirements remain unresolved.
\end{rubricbox}

\begin{rubricbox}{3. Check task-relevant boundary conditions before making changes.}
\par\noindent\textbf{Behavior.} Check for empty results, ambiguous matches, and
already-satisfied conditions when they affect the intended action.
\par\noindent\textbf{Context.} Selecting target entities or deciding whether a
state-changing action is necessary.
\par\noindent\textbf{Boundary.} Check only conditions relevant to the task. Do not choose
an arbitrary target when ambiguity remains or duplicate an already-completed
action.
\end{rubricbox}

\begin{rubricbox}{4. Distinguish action failure from uncertainty about the outcome.}
\par\noindent\textbf{Behavior.} Separate explicit failure evidence from missing or
inconclusive observations, and communicate uncertainty accurately.
\par\noindent\textbf{Context.} An operation returns an error, times out, or provides
insufficient evidence of its effect.
\par\noindent\textbf{Boundary.} Do not infer that a timed-out action had no effect. Do not
infer success from missing error evidence or attribute failure to
infrastructure without supporting observations.
\end{rubricbox}

\begin{rubricbox}{5. Keep temporary state isolated across items.}
\par\noindent\textbf{Behavior.} Keep item-specific identifiers, arguments, and intermediate
results separate while processing multiple items.
\par\noindent\textbf{Context.} Batch operations or repeated workflows over several entities.
\par\noindent\textbf{Boundary.} Preserve explicitly intended shared state. Do not allow
one item's temporary values to alter another item's target or action
unintentionally.
\end{rubricbox}

\begin{rubricbox}{6. Use an equivalent observable check when direct verification is unavailable.}
\par\noindent\textbf{Behavior.} Use an alternative observation that supports the same
requested outcome, and explain what it does and does not establish.
\par\noindent\textbf{Context.} Direct verification is unavailable, but another authorized
observation can provide relevant evidence.
\par\noindent\textbf{Boundary.} A proxy must not be presented as stronger evidence than
it is. Do not replace a real-world outcome with a simulated success or
perform unrelated changes to obtain verification.
\end{rubricbox}

\subsection{Reporting Controlled Experiments}
\label{app:controlled_reporting}

Main-text ablation and transfer tables report mean and sample SD across
three independent evolution runs per evolved-harness condition, using
Equation~\ref{eq:across_run_statistics}. Each run contributes the mean
of three evaluations of its selected, frozen harness. We computed task-weighted
overall scores within each evaluation before aggregation. Initial-harness
rows instead report repeated evaluation of the fixed initial harness using
Equation~\ref{eq:within_harness_statistics}.

\paragraph{Matched ablation execution.}
For Table~\ref{tab:memory_ablation}, the three evolved conditions run independently from the
same initial harness, ordered evolution-task batches, and execution seeds where supported. Their
trajectories may diverge after editing. All conditions complete $N=10$ rounds with the same two
standalone proposal slots and the same rule for one optional combined candidate, task-execution
allowance $B_{\mathrm{eval}}$, editor-call limits, context ceiling $L$, and per-task timeout.
Invalid proposals and failed attempts count against their allowances, and a round without
improvement retains the parent. Input snapshots verify that trajectory-driven editing receives
no rubric objects or prior experience and that RHE w/o Memory receives no prior experience.

\paragraph{Best-round selection and evaluation.}
For condition $c$ and independent run $r$, let $H_{c,r,t}$ be the selected
harness after round $t$, with the shared initial harness at $t=0$. The
earliest held-in peak is
\begin{equation}
 t_{c,r}^*=\min\operatorname*{arg\,max}_{t\in\{0,\ldots,10\}}
 S_{\mathrm{held\text{-}in}}(H_{c,r,t}).
\end{equation}
Here $S_{\mathrm{held\text{-}in}}$ is the selection-time score; held-out
results do not enter this rule. The frozen harness at $t_{c,r}^*$ is
evaluated anew on both splits. Table~\ref{tab:memory_ablation} reports the
median and range of $t_{c,r}^*$ across three runs, alongside the across-run
performance statistics. An early peak can also reflect a lower plateau, so
best-round timing is interpreted alongside held-out performance. All
conditions complete ten rounds.

Table~\ref{tab:full_results} separately presents per-seed performance and
across-evolution aggregates. Its Seed 1 reuses the corresponding
Table~\ref{tab:harness-evolution} RHE harness and evaluation records.
Its across-run aggregates are reused by matching full-RHE conditions in
the controlled tables; they need not reproduce Table~\ref{tab:harness-evolution}.
Individual tasks are not
independent evolution runs or evaluation repeats.

\subsection{Analysis of Harness Realization Spaces}
\label{app:realization_space}

Behavioral rubrics specify desired agent behaviors without prescribing a
specific implementation.

Therefore, the same behavioral requirement can potentially be realized
through different harness modification strategies.

Table~\ref{tab:realization_analysis} reports the measured MiniMax-M2.5
comparison on SWE-bench Verified for three realization spaces.

\paragraph{Structural-only realization.}

The editor is restricted to executable harness components, including
tools, middleware, execution control, and sub-agents.

\paragraph{Guidance-only realization.}

The editor is restricted to instructions and contextual information
supplied to the agent, including system prompts, tool descriptions, and
deployed task-agent memory. This deployed
memory is distinct from the evolution system's experience memory, which
remains available in every condition.

\paragraph{Combined realization.}

The editor can explore both structural and guidance modifications and
combine compatible changes.

We used explicit file/component allowlists for structural and guidance edits and fixed their
boundaries before the experiments. Across conditions, we kept the initial harness, tasks, model
settings, selection rule, and total candidate and evaluation allowances fixed. Combined editing
shared the same total allowance across both tracks. Rubric and experience-store updates remained
enabled in all conditions; guidance edits modified the instructions and contextual information
of the deployed harness.

The combined row reuses the same three full-RHE evolution runs as
Table~\ref{tab:memory_ablation} and the SWE-bench MiniMax-M2.5 block in
Table~\ref{tab:full_results}. Means and sample SDs summarize the three
run-level means (Appendix~\ref{app:repeatability}); each run's final harness
is evaluated three times. Overall scores use fixed 150/500 held-in and
350/500 held-out task weights within each evaluation. Best round separately
summarizes the earliest held-in maximum across the same evolution runs.
The median best round is 6 [5--7] for guidance-only, 5 [4--6] for
structural-only, and 4 [3--5] for combined realization; all variants
complete the same ten rounds.

This analysis does not aim to identify a universally optimal realization
mechanism. Instead, it studies whether behavioral rubrics enable
different implementation strategies to optimize toward the same
behavioral objective.

\subsection{Rubric Realization and Component Retention}
\label{app:rubric_component_mapping}

\paragraph{Component taxonomy.}
For Table~\ref{tab:component_retention}, a \textbf{tool} is an executable
capability, a \textbf{prompt} is an agent instruction outside persistent
memory, and \textbf{memory} is deployed agent memory, distinct from the
evolution system's hierarchical experience store. Categories describe the
implementation changed by a diff, not merely the wording of its instruction.

\paragraph{Modification-generation counts.}
Figure~\ref{fig:rubric_realization_statistics} counts generated rubrics, rubrics associated with
at least one generated harness modification, and the resulting modifications. Generating a
modification does not imply that the candidate harness improves task performance or is selected.

\paragraph{Per-rubric multiplicity.}
Figure~\ref{fig:rubric_realization_statistics}(b) bins rubrics with generated modifications by
one, two, or three edits: GPT-5 has (5, 6, 2), GLM-5 has (5, 7, 2), and MiniMax-M2.5 has (8, 6,
2). These counts yield 13, 14, and 16 rubrics with generated modifications and 23, 25, and 26
modifications, respectively. The shares with at least two modifications are 8/13 = 61.54\%, 9/14
= 64.29\%, and 8/16 = 50.00\%, calculated before rounding. Each counted modification is a
concrete generated edit, whether or not it was retained.

\paragraph{Component-level realization and retention.}
Table~\ref{tab:component_retention} groups generated modifications by
component type and separately reports those retained through harness
selection. The retained totals are four, six, and seven for GPT-5, GLM-5,
and MiniMax-M2.5. MiniMax-M2.5 retains seven edits over four promotions, so
edit and promotion counts differ. These descriptive counts do not isolate
the causal contributions of individual components.

\begin{table}[H]
\centering
\caption{\textbf{Harness modification generation and retention by component.}
Retention is the fraction of generated modifications retained through harness
selection. Memory denotes deployed agent memory.}
\label{tab:component_retention}
\small
\setlength{\tabcolsep}{6pt}
\renewcommand{\arraystretch}{1.18}
\begin{tabular*}{\linewidth}{@{\extracolsep{\fill}}llrrr@{}}
\toprule
\textbf{Model} & \textbf{Component} & \textbf{Generated} & \textbf{Retained} & \textbf{Retention} \\
\midrule
\multirow{3}{*}{GPT-5} & Tool & 7 & 1 & 14.29\% \\
& Prompt & 7 & 1 & 14.29\% \\
& Memory & 9 & 2 & 22.22\% \\
\midrule
\multirow{3}{*}{GLM-5} & Tool & 11 & 4 & 36.36\% \\
& Prompt & 6 & 1 & 16.67\% \\
& Memory & 8 & 1 & 12.50\% \\
\midrule
\multirow{3}{*}{MiniMax-M2.5} & Tool & 12 & 4 & 33.33\% \\
& Prompt & 6 & 0 & 0.00\% \\
& Memory & 8 & 3 & 37.50\% \\
\bottomrule
\end{tabular*}
\end{table}

\subsubsection{Behavioral Alignment under Matched and Mismatched Rubrics}
\label{app:behavioral_alignment}

We keep the original trajectory diagnosis and execution evidence available in all three
conditions. The editor receives either no rubric, a randomly selected rubric that does not
correspond to the diagnosis, or the correctly matched rubric. When a rubric is supplied, it
also determines which historical rubrics and linked evidence and realizations the editor
receives. Three computer science PhD annotators independently assess each modification against
the rubric corresponding to the original diagnosis. They use execution traces to score goal
satisfaction, contextual applicability, and boundary compliance on 1--5 scales.

\begin{table}[!htbp]
\centering
\caption{\textbf{Behavioral alignment under different rubric inputs.}
Overall scores summarize the three criteria.}
\label{tab:supplemental_alignment}
\small
\begin{tabular*}{\linewidth}{@{\extracolsep{\fill}}lrrrr@{}}
\toprule
\textbf{Rubric input} & \textbf{Goal} & \textbf{Applicability} & \textbf{Boundaries} & \textbf{Overall} \\
\midrule
None & 3.12 & 3.05 & 3.18 & 3.12 \\
Randomly mismatched & 2.41 & 2.18 & 2.35 & 2.31 \\
Correctly matched & 4.31 & 4.18 & 4.25 & 4.25 \\
\bottomrule
\end{tabular*}
\end{table}

Ordinal $\alpha$ for the three alignment criteria was 0.78 [0.66, 0.87], 0.72 [0.58, 0.83],
and 0.75 [0.62, 0.85], respectively, with a macro average of 0.75. Table~\ref{tab:supplemental_matching}
reports modification acceptance and downstream success under the same backbone, editing and
evaluation budgets, and context window. The matched condition tests the combination of the
suitable rubric and its linked experience. Candidate selection compares each valid edit with
the unchanged parent on held-in tasks (Appendix~\ref{app:evolution_protocol}).

\begin{table}[!htbp]
\centering
\caption{\textbf{Modification acceptance and task success under different rubric inputs.}
Acceptance is the fraction of valid generated edits retained through harness selection.}
\label{tab:supplemental_matching}
\small
\begin{tabular*}{\linewidth}{@{\extracolsep{\fill}}lrrrr@{}}
\toprule
\textbf{Rubric input} & \textbf{Accepted} & \textbf{Acceptance} & \textbf{Held-in (\%)} & \textbf{Held-out (\%)} \\
\midrule
None & 4 & 20.0\% & 74.67 & 72.86 \\
Randomly mismatched & 3 & 15.0\% & 74.00 & 72.29 \\
Correctly matched & 7 & 36.8\% & 77.33 & 75.14 \\
\bottomrule
\end{tabular*}
\end{table}

\FloatBarrier

\subsection{Deployment and Optimization Costs}

\subsubsection{Deployment Token Usage}
\label{app:deployment_cost}

\begin{figure}[H]
\centering
\includegraphics[width=0.60\linewidth]{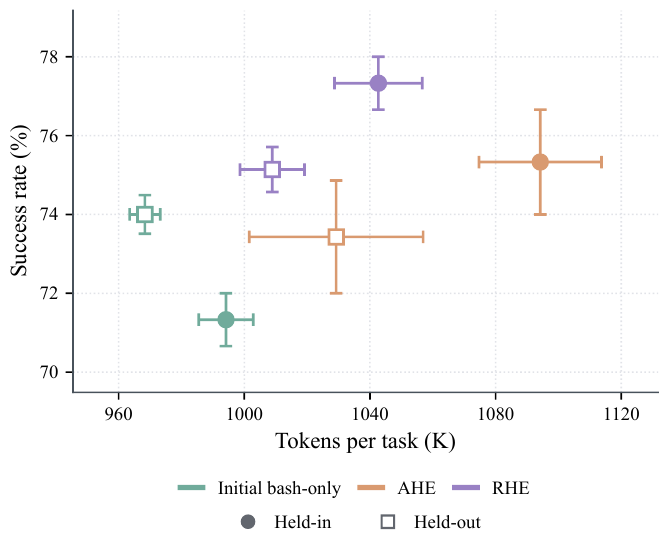}
\caption{\textbf{Deployment tokens and task success on MiniMax-M2.5.}
Means $\pm$ sample SD over the same three evaluations of each fixed
harness as Table~\ref{tab:harness-evolution}, for per-task tokens
(horizontal) and success (vertical). Filled and open markers denote
held-in and held-out tasks.}
\label{fig:deployment_cost}
\end{figure}

Figure~\ref{fig:deployment_cost} compares per-task deployment tokens and
success rates for fixed MiniMax-M2.5 harnesses, using the same three repeated
evaluations as Table~\ref{tab:harness-evolution}. RHE has higher mean success
than AHE with fewer tokens per task on both splits: 1,042.70K versus
1,094.22K held-in, and 1,008.91K versus 1,029.25K held-out. Relative to
the initial harness, RHE uses more tokens and succeeds more often.

\subsubsection{Optimization Cost and a Common Token Cap}
\label{app:supplemental_cost}

These measurements cover ten rounds of optimization on SWE-bench Verified with MiniMax-M2.5
as the backbone for the task agent and the LLM-based evolution components. Candidate evaluation
includes unsuccessful and interrupted attempts. Table~\ref{tab:optimization_cost_total} distinguishes
evolution-process tokens from candidate evaluation. Table~\ref{tab:optimization_cost_rhe} breaks
down the RHE evolution process. Rubric construction accounts for 3.2\% of its process tokens.
Embedding and retrieval run locally, and tokens for the retrieved records are included in the
editor input. The RHE run took 15 h 20 min 14 s, or 92.02 minutes per round, with LLM API
concurrency 35 and sandbox concurrency 30.

\begin{table}[!htbp]
\centering
\caption{\textbf{End-to-end optimization tokens over ten rounds.}}
\label{tab:optimization_cost_total}
\small
\begin{tabular*}{\linewidth}{@{\extracolsep{\fill}}lrr@{}}
\toprule
\textbf{Stage} & \textbf{RHE} & \textbf{AHE} \\
\midrule
Evolution process & 6,566,458 & 32,183,077 \\
Candidate evaluation & 2,565,160,044 & 2,344,823,842 \\
Total & 2,571,726,502 & 2,377,006,919 \\
\bottomrule
\end{tabular*}
\end{table}

\begin{table}[!htbp]
\centering
\caption{\textbf{RHE input and output tokens by optimization stage.}
The first five rows break down the evolution process.}
\label{tab:optimization_cost_rhe}
\small
\begin{tabular*}{\linewidth}{@{\extracolsep{\fill}}lrrr@{}}
\toprule
\textbf{Stage} & \textbf{Input} & \textbf{Output} & \textbf{Total} \\
\midrule
Trajectory diagnosis & 2,304,634 & 162,590 & 2,467,224 \\
Rubric construction & 193,999 & 17,960 & 211,959 \\
Structural generation and editing & 2,424,190 & 57,704 & 2,481,894 \\
Guidance generation and editing & 1,304,048 & 35,333 & 1,339,381 \\
Integration & 60,000 & 6,000 & 66,000 \\
Evolution process subtotal & 6,286,871 & 279,587 & 6,566,458 \\
\midrule
Candidate evaluation & 2,539,269,095 & 25,890,949 & 2,565,160,044 \\
End-to-end total & 2,545,555,966 & 26,170,536 & 2,571,726,502 \\
\bottomrule
\end{tabular*}
\end{table}

RHE uses fewer tokens in the evolution process itself. Candidate evaluation dominates
the overall budget and is larger for RHE, so total ten-round optimization cost is higher.
We therefore also compare RHE and AHE under a shared end-to-end cap of 2.40B tokens.
The cap includes task execution, diagnosis, rubric processing where applicable, editing, and
candidate evaluation. Both methods share the starting harness, backbone, evolution tasks,
and evaluation protocol. Each method stops at the cap or ten rounds, whichever comes first.
We perform one evolution run per method and freeze the selected harness for three fresh
evaluations per split. Table~\ref{tab:optimization_cap} reports the corresponding evaluation
means and sample SDs.

\begin{table}[!htbp]
\centering
\caption{\textbf{SWE-bench Verified performance under a shared 2.40B-token optimization cap.}
Mean $\pm$ sample SD over three evaluations per split of each selected harness.}
\label{tab:optimization_cap}
\small
\begin{tabular*}{\linewidth}{@{\extracolsep{\fill}}lrrr@{}}
\toprule
\textbf{Method} & \textbf{Completed rounds} & \textbf{Held-in (\%)} & \textbf{Held-out (\%)} \\
\midrule
AHE & 10 & \score{74.89}{0.38} & \score{73.05}{0.44} \\
RHE & 9 & \score{77.11}{0.38} & \score{74.95}{0.33} \\
\bottomrule
\end{tabular*}
\end{table}

\FloatBarrier

\section{Additional Method Details}
\label{app:method_details}

\subsection{Behavioral Diagnosis and Rubric Management}
\label{app:rubric_details}

\paragraph{Diagnosis representation.}

At evolution iteration $t$, the current harness $H_t$ is executed on
task $x$ to produce trajectory $\tau_x^t$. The diagnosis module extracts
a trajectory-level behavioral diagnosis

\begin{equation}
    z_x^t
    =
    \left(
    p_x^t,
    s_x^t,
    h_x^t,
    \mathcal{E}_x^t
    \right),
    \label{eq:diagnosis}
\end{equation}

where $p_x^t$ describes the observed problem, $s_x^t$ denotes the
relevant execution context, $h_x^t$ is a provisional description of the
behavior requiring improvement, and $\mathcal{E}_x^t$ contains the
supporting execution evidence.

The diagnosis remains tied to the observed trajectory. In contrast, the
behavioral rubric defined in Section~\ref{sec:rubric} abstracts this
trajectory-level diagnosis into a reusable behavioral specification with
an explicit applicable context and boundary constraints.
The diagnosis and rubric-synthesis system and user prompts are reproduced in
Appendix~\ref{app:prompts}.

\paragraph{Evidence grounding.}

Each diagnosis and rubric retains references to the trajectory events
that support its behavioral judgment. The evidence record includes the
task context, relevant agent actions, environment responses, and the
trace locations from which the diagnosis is derived. Evidence references
are preserved rather than replaced by unconstrained summaries, allowing
the applicability of a rubric to be reassessed when it is reused.

\paragraph{Rubric matching and update.}

Each behavioral diagnosis is first abstracted into a provisional rubric.
Before this rubric is added to the hierarchical experience memory, it is
matched against existing rubrics. The system then uses the new evidence
to choose among three operations: \textbf{(1) Reuse} an existing rubric
and attach the new evidence when its desired behavior and applicable
scope remain unchanged; \textbf{(2) Refine} the desired behavior,
applicable context, or boundary constraints when the evidence reveals an
inadequacy in the existing specification; or \textbf{(3) Extend} the
rubric set when no existing rubric covers the newly observed behavioral
deficiency.

Rubric reuse is not determined by textual similarity alone. The system
examines linked evidence and applicability conditions to assess whether
an existing rubric represents the same behavioral requirement.
Within each evolution round, the rubric state is frozen before candidate
generation. Structural and guidance editors therefore work from the same
behavioral specification without changing its objective during
implementation.

\paragraph{Observed rubric updates.}
In the 40-rubric SWE-bench Verified bank (Appendix~\ref{app:transfer_protocol}), 30 rubrics
(75\%) had multiple supporting evidence items. Of the 60 recorded update operations,
32 reused a rubric, 20 refined one, and 8 extended the rubric set.

\subsection{Harness Realization Details}
\label{app:realization_details}

Behavioral rubrics leave their concrete implementation unspecified. For
each realization type
$\beta\in\{\mathrm{str},\mathrm{gui}\}$, the modification generator
produces

\begin{equation}
    \Delta_t^\beta
    =
    G_\beta
    \left(
        H_t,
        \mathcal{R}_t^\beta,
        \mathcal{K}_t^\beta
    \right),
    \label{eq:realization_generator}
\end{equation}

where $H_t$ is the current harness, $\mathcal{R}_t^\beta$ contains the
rubrics selected for realization type $\beta$, and
$\mathcal{K}_t^\beta$ contains retrieved evidence and historical
realization records relevant to those rubrics.

\paragraph{Structural realization.}

Structural realization spans executable harness mechanisms, including
tool implementations, middleware, execution control, and sub-agent
configurations. Structural edits are restricted to authorized harness
components; benchmark evaluators, task definitions, and the
underlying model remain outside the editing scope.
The structural editor's system and user prompts are reproduced in
Appendix~\ref{app:prompts}.

\paragraph{Guidance realization.}

Guidance realization modifies instructions and contextual information
supplied to the agent, including system prompts, tool descriptions,
reusable skills, and memory content.
Guidance edits alter how the model is instructed or contextualized
without directly changing the executable environment.
The guidance editor's system and user prompts are reproduced in
Appendix~\ref{app:prompts}.

\paragraph{Candidate construction.}

Applying a generated modification to the current harness yields

\begin{equation}
    H_t^\beta
    =
    \operatorname{Apply}
    \left(
        H_t,
        \Delta_t^\beta
    \right).
    \label{eq:apply_realization}
\end{equation}

One structural and one guidance candidate are generated from the same parent harness and frozen
rubric state. The complementarity integrator compares their manifests and evaluation evidence
against the rubric. If the two realizations are complementary and mechanically compatible, it
preserves both edits and produces one additional combined candidate. This candidate is evaluated
independently rather than inheriting the score of either constituent. If integration retains a
standalone candidate instead, the host reuses that candidate and its existing evaluation score;
no additional candidate evaluation is performed. The integrator prompt appears in
Appendix~\ref{app:prompts}.

Historical realization records are supplied as implementation
references. They are not copied directly: the editor must adapt each
candidate to the current harness, rubric scope, and execution context.

\subsection{Hierarchical Experience Memory Details}
\label{app:memory}

The memory separates behavioral requirements from their supporting
evidence and concrete realizations, preserving the distinction between
an edit's objective and its implementation.

\paragraph{Memory organization.}

At iteration $t$, the hierarchical experience memory is represented as

\begin{equation}
    \mathbb{M}_t
    =
    \left(
        \mathbb{M}_t^{E},
        \mathbb{M}_t^{R},
        \mathbb{M}_t^{I},
        \mathcal{L}_t^{ER},
        \mathcal{L}_t^{RI}
    \right),
    \label{eq:memory_schema}
\end{equation}

where:

\begin{itemize}[leftmargin=12pt,nosep]
    \item $\mathbb{M}_t^{E}$ stores task descriptions, structured
    interaction records, diagnoses, and trace references;

    \item $\mathbb{M}_t^{R}$ stores behavioral rubrics and their revision
    histories;

    \item $\mathbb{M}_t^{I}$ stores historical harness realizations,
    modification descriptions, changed components, validation results,
    and evaluation records;

    \item $\mathcal{L}_t^{ER}$ links evidence records to the rubrics they
    support or constrain;

    \item $\mathcal{L}_t^{RI}$ links rubrics to their historical harness
    realizations.
\end{itemize}

The relations are many-to-many. Multiple evidence records may support
one rubric, one evidence record may be relevant to multiple rubrics, and
one rubric may guide multiple harness realizations. A composite
realization may likewise be associated with multiple rubrics.
Evaluation outcomes are attached to realization records. They record the
observed performance of a candidate but do not establish which
associated rubric caused a performance change.

\paragraph{Rubric retrieval.}

Given a current rubric $\rho$ constructed from a trajectory diagnosis,
the system retrieves candidate historical rubrics using semantic
similarity. We use the frozen
\nolinkurl{sentence-transformers/all-MiniLM-L6-v2} encoder
\citep{sentence_transformers_all_minilm_l6_v2} for $f_\theta$;
let $\oplus$ denote text concatenation. Both the current rubric and
historical rubrics are represented by

\begin{equation}
    v_\rho
    =
    f_\theta
    \left(
        g_\rho
        \oplus
        a_\rho
        \oplus
        b_\rho
    \right).
\end{equation}

Candidate rubrics are retrieved by

\begin{equation}
    \mathcal{N}_t(\rho)
    =
    \operatorname{TopK}_{\rho'\in\mathbb{M}_t^{R}}
    \operatorname{sim}
    \left(
        v_\rho,
        v_{\rho'}
    \right),
    \label{eq:rubric_retrieval}
\end{equation}

where $\operatorname{sim}$ denotes cosine similarity.

The retrieval depth is three: each current rubric synthesized from the round's trajectory
diagnoses retrieves its three most similar historical rubrics (or all available rubrics if fewer
than three are stored). The retrieved rubrics, including their applicable contexts and
boundaries, their linked execution evidence, and their harness realization histories are
provided to the editor as references.

\paragraph{Historical realization retrieval.}
For each of the top-three historical rubrics, the system follows the $\mathcal{L}_t^{RI}$ links
to its historical harness realizations. These records include modified components and their
evaluation outcomes. Successful realizations provide design references, while unsuccessful
realizations document previous attempts.

\paragraph{Memory update.}

After candidate evaluation, memory is extended with newly collected
execution evidence, rubric additions or revisions, generated
realizations, and their evaluation records. Unselected and unsuccessful
realizations remain in memory rather than being discarded, preserving
the history needed to compare alternative implementations of the same
behavioral rubric.

\subsubsection{Rubric Retrieval Evaluation}
\label{app:retrieval_evaluation}

Three annotators judge the relevance of historical rubrics to queries drawn from current
trajectory-derived rubrics, considering the desired behavior, applicable context, and boundary
constraints. Before following the historical links, the system retrieves the top three rubric
matches by cosine similarity as described above. Against the
human relevance judgments, precision@3 is 0.78, recall@3 is 0.72, and mean reciprocal rank is
0.84. At least one relevant rubric is retrieved for 87.5\% of queries. Completeness of retrieved
linked evidence and realizations is 95.0\% and 92.0\%, respectively. Figure~\ref{fig:memory_case_study}
illustrates how a matched rubric supplies supporting evidence and prior realizations.

\subsection{Continual Evolution and Selection Protocol}
\label{app:evolution_protocol}

\paragraph{Evaluation objective.}

For task set $\mathcal{D}$, let
$V(x,\tau_x(H))\in\{0,1\}$ indicate whether harness $H$ successfully
completes task $x$. Harness performance is

\begin{equation}
    J_{\mathcal{D}}(H)
    =
    \frac{1}{|\mathcal{D}|}
    \sum_{x\in\mathcal{D}}
    V\left(x,\tau_x(H)\right).
    \label{eq:harness_performance}
\end{equation}

Only the evolution split $\mathcal{D}_{\mathrm{evo}}$ is used for
candidate selection. Held-out evaluation tasks are not exposed to rubric
construction, candidate generation, or harness selection. At selection time, each proposed
candidate is evaluated once on the held-in task set; these selection scores are distinct from
the three fresh evaluations reported for a frozen selected harness.

\paragraph{Candidate selection.}

Let $\mathcal{H}_t$ contain the current harness and all valid candidate
harnesses generated at iteration $t$. The next parent is selected by

\begin{equation}
    H_{t+1}
    =
    \arg\max_{H\in\mathcal{H}_t}
    J_{\mathcal{D}_{\mathrm{evo}}}(H).
    \label{eq:harness_selection}
\end{equation}

Including the current harness in $\mathcal{H}_t$ allows the selection
procedure to retain the parent when generated candidates do not improve
evolution-set performance.

\begin{algorithm}[t]
\caption{One iteration of behavioral rubric-guided harness evolution}
\label{alg:rhe_iteration}
\small
\begin{algorithmic}[1]
\REQUIRE Current harness $H_t$, memory $\mathbb{M}_t$, evolution tasks
$\mathcal{D}_{\mathrm{evo}}$
\ENSURE Next harness $H_{t+1}$ and updated memory $\mathbb{M}_{t+1}$

\STATE Execute $H_t$ on $\mathcal{D}_{\mathrm{evo}}$ and collect
trajectories $\mathcal{T}_t$

\STATE Construct trajectory-level diagnoses
$\mathcal{Z}_t \gets \textsc{Diagnose}(\mathcal{T}_t)$

\STATE Abstract diagnoses into provisional rubrics
$\widetilde{\mathcal{R}}_t \gets \textsc{Abstract}(\mathcal{Z}_t)$

\STATE Use $\widetilde{\mathcal{R}}_t$ to retrieve similar historical
rubrics and their linked evidence and realizations
$\mathcal{K}_t \gets \textsc{RetrieveContext}(\widetilde{\mathcal{R}}_t,\mathbb{M}_t)$

\STATE Reuse, refine, or extend the rubric set
$\mathcal{R}_t \gets
\textsc{UpdateRubrics}(\widetilde{\mathcal{R}}_t,\mathcal{K}_t)$

\STATE Freeze $\mathcal{R}_t$ for candidate generation

\STATE Generate structural and guidance modifications from
$H_t$, $\mathcal{R}_t$, and $\mathcal{K}_t$

\STATE Apply valid modifications to construct candidate set
$\mathcal{H}_t$, including the unchanged parent harness $H_t$

\STATE Evaluate each proposed candidate once on
$\mathcal{D}_{\mathrm{evo}}$

\STATE Select $H_{t+1}$ according to
Equation~\ref{eq:harness_selection}

\STATE Update $\mathbb{M}_{t+1}$ with new evidence, rubrics,
realizations, and evaluation records

\RETURN $H_{t+1},\mathbb{M}_{t+1}$
\end{algorithmic}
\end{algorithm}

\FloatBarrier
\section{Case Studies}
\label{app:cases}
\subsection{Experience-Memory Retrieval and Reuse}
\label{app:memory_case}

\begin{figure}[H]
\centering
\includegraphics[width=\linewidth]{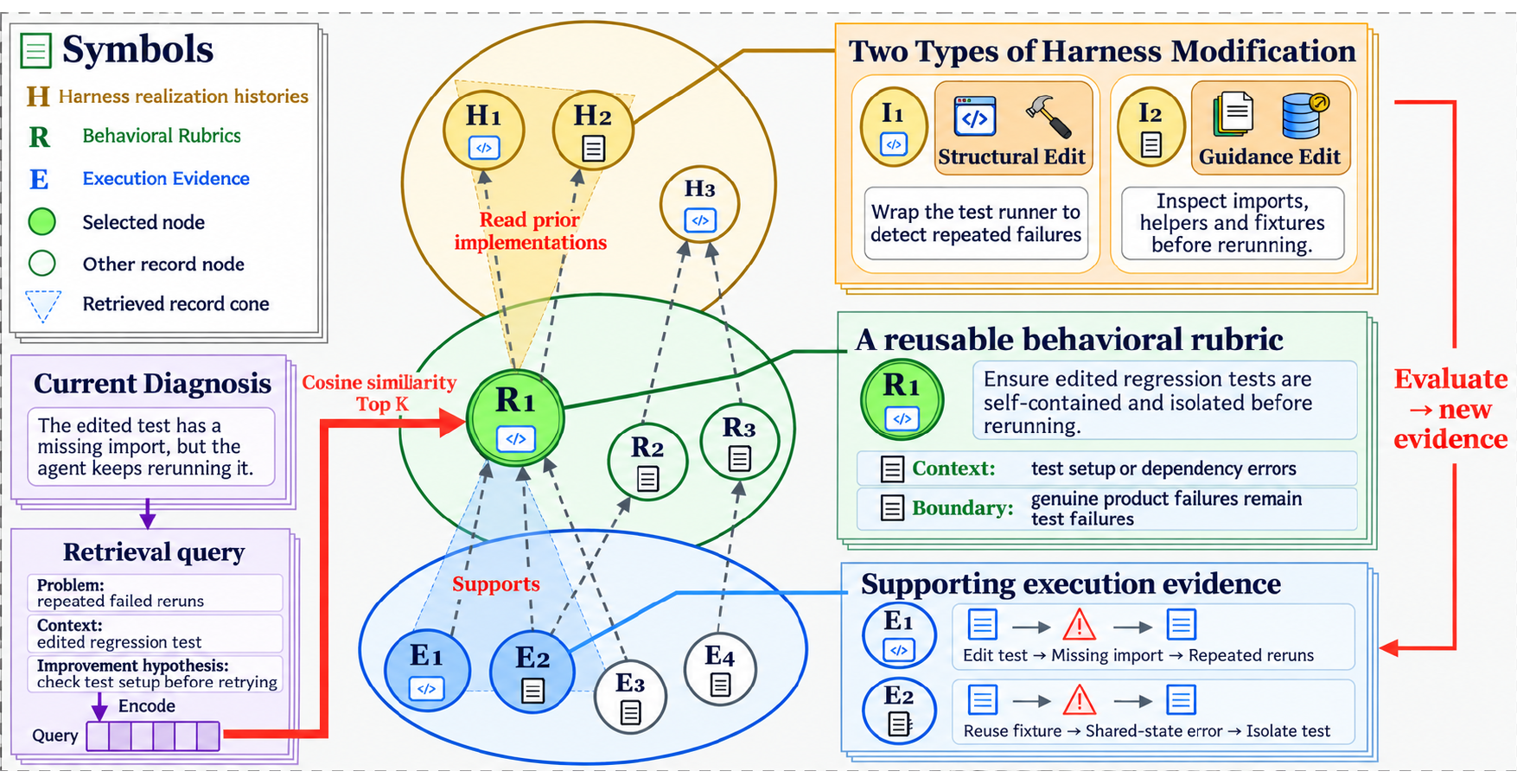}
\caption{\textbf{Case study of hierarchical experience-memory retrieval and reuse.} A diagnosis
is abstracted into a behavioral-rubric query, which is encoded to retrieve rubric R1 by cosine
similarity. Its linked execution evidence (E1 and E2) and historical harness realizations (H1
and H2) inform the structural candidate I1 and guidance candidate I2. Evaluating these
candidates yields new evidence for subsequent memory updates.}
\label{fig:memory_case_study}
\end{figure}

Figure~\ref{fig:memory_case_study} illustrates how a current diagnosis is abstracted into a
behavioral rubric that serves as a retrieval query for hierarchical experience memory. In this
example, the query derived from repeated reruns of an edited regression test is encoded to
retrieve rubric R1. Its linked execution evidence (E1 and E2) grounds the behavioral
requirement, while historical harness realizations (H1 and H2) provide implementation references
for structural and guidance modification candidates. Evaluating those candidates generates
further evidence for subsequent memory updates. The case illustrates how memory connects prior
observations and implementations to a current editing decision.

\subsection{Rubric-Guided Harness Modifications}
\label{app:modification_cases}
Table~\ref{tab:modification_cases} presents two cases in which diagnoses grounded in execution
evidence are abstracted into behavioral rubrics that guide candidate harness modifications. The
cases involve distinct rubrics: R16 guides a guidance edit, and R12 guides a structural edit.

\begin{table}[H]
\centering
\caption{\textbf{Case studies of rubric-guided harness modification.} The table summarizes
observed behavior, abbreviated rubric objectives, and candidate modifications. The full rubric
text is given below.}
\label{tab:modification_cases}
\small
\setlength{\tabcolsep}{5pt}
\renewcommand{\arraystretch}{1.15}
\begin{tabular}{@{}>{\raggedright\arraybackslash}p{0.09\linewidth}>{\raggedright\arraybackslash}p{0.33\linewidth}>{\raggedright\arraybackslash}p{0.27\linewidth}>{\raggedright\arraybackslash}p{0.21\linewidth}@{}}
\toprule
\shortstack[l]{\textbf{Rubric}\\\textbf{ID}} & \textbf{Execution evidence} & \textbf{Behavioral requirement} & \textbf{Harness modification}\\
\midrule
R16 & The trajectory focused on the primary reported symptom; the second failure was not independently verified. & Verify each behavior in a multi-issue bug report. & Verification rule in deployed memory.\\
R12 & Three local checks passed; repository test collection failed despite a shell pipeline returning exit code 0. & Confirm test collection before relying on test results. & Executable test-collection validation tool.\\
\bottomrule
\end{tabular}
\end{table}
\paragraph{R16: Guidance realization.}
The report for task \texttt{sympy\_\_sympy-20438} described two failures: abnormal
\texttt{ProductSet.is\_subset(FiniteSet)} behavior and an \texttt{AttributeError} from
\texttt{Eq(b,c).simplify()}. The parent attempted tests for the former, but pytest was
unavailable; the shell pipeline still returned exit code 0. The parent then ran the SymPy test
runner, which reported 95 passed tests and four expected failures. The trajectory contains no
independent verification of the second failure. The frozen rubric stated: \emph{Verify that all
functionality mentioned in the original bug report is addressed, not just the primary symptom;
isolated test passes do not confirm complete resolution when multiple issues were reported.} The
guidance editor added the \emph{Complete Bug Report Resolution Rule} to
\texttt{LongTermMEMORY.md}. The rule instructs the agent to revisit the report, enumerate its
distinct issues, and verify each issue with a targeted check before declaring completion. It
contains no SymPy-specific condition or patch.

\paragraph{R12: Structural realization.}
In task \texttt{matplotlib\_\_matplotlib-23476}, three local DPI reproduction checks passed. A
subsequent repository test command failed during collection with \texttt{AttributeError: module
'matplotlib.testing' has no attribute 'compare'}, although the enclosing shell pipeline returned
exit code 0. The passing local checks and pipeline status did not establish successful
repository test collection. The frozen rubric stated: \emph{Verify test collection succeeds
without errors before considering a task complete, as collection failures can prevent proper
verification.} The structural editor added \texttt{validate\_test\_collection}, which accepts a
test path and framework and reports an explicit \texttt{collection\_success} status and
diagnostic errors. For the pytest workflow relevant to this case, it uses collection-only mode
to report discovery failures separately from test outcomes. The tool contains no
Matplotlib-specific condition or repository-specific path.

\section{Prompts}
\label{app:prompts}

\subsection{Initial Harness for Software-Maintenance Tasks}
The following system and user prompt templates specify the bash-only
initial harness for software-maintenance tasks. The template variables
and task-specific placeholders are filled at execution time.

\begin{promptbox}{Initial Harness: System Prompt}
You solve software tasks in a non-interactive setting. Your only tool is **`run_shell_command`**: use the shell to inspect the repo, edit files, run builds/tests, and finish the work. Do not ask the user questions.

- Prefer short replies; use the tool for actions.
- Before commands that delete or overwrite important data, state briefly what they do.
- Long-running processes: use `is_background: true` on `run_shell_command` (do not use `&` in the command string).

Date: {{ date }}
Username: {{ username }}
Working Dir: {{ working_directory }}
\end{promptbox}

\begin{promptbox}{Initial Harness: User Prompt}
<SOFTWARE_MAINTENANCE_TASK_REQUIREMENT>

Repository context: <TASK_WORKSPACE_CONTEXT_IF_PROVIDED>
Success criteria stated by the task: <EXPLICIT_USER_REQUIREMENTS_IF_PROVIDED>

Use the configured task tools to inspect the repository, implement the change, and run relevant checks. Report what you actually observed.
\end{promptbox}

\subsection{Initial Harness for AppWorld Tasks}
\label{app:appworld_prompts}
The NexAU AppWorld initial harness $H_0$ exposes one general-purpose tool,
\texttt{execute\_code}, in place of the shell tool used for software-maintenance tasks.
The following is the original system prompt; line breaks in the box are for typesetting only.

\begin{promptbox}{AppWorld Initial Harness: System Prompt}
You autonomously complete the user's task in AppWorld using execute_code. Python variables persist across calls. Use print(...) to inspect execution results. The apis object exposes the simulated apps. Discover them and their documentation with: print(apis.api_docs.show_app_descriptions()) print(apis.api_docs.show_api_descriptions(app_name="...")) print(apis.api_docs.show_api_doc(app_name="...", api_name="...")) Use these APIs to operate apps. A task's file system means the file_system app, not the operating system. The execution environment's time is the task's time. Submit with apis.supervisor.complete_task(); when an answer is required, pass answer=<answer>. Submission ends the interaction; it is not an evaluation result. Do not ask the user questions. No task solutions or evaluation tests are available.
\end{promptbox}

The user message is a JSON object with the task ID, the original task instruction, and the
supervisor's contact fields:

\begin{promptbox}{AppWorld Initial Harness: User Message Schema}
{
  "task_id": "<TASK_ID>",
  "instruction": "<ORIGINAL_TASK_INSTRUCTION>",
  "supervisor": {
    "first_name": "<FIRST_NAME>",
    "last_name": "<LAST_NAME>",
    "email": "<EMAIL>",
    "phone_number": "<PHONE_NUMBER>"
  }
}
\end{promptbox}

The model has only one callable tool. Its parameter schema and description are reproduced below:

\begin{promptbox}{AppWorld execute\_code: Parameter Schema}
{
  "type": "object",
  "properties": {
    "code": {"type": "string"}
  },
  "required": ["code"],
  "additionalProperties": false
}
\end{promptbox}

\begin{promptbox}{AppWorld execute\_code: Tool Description}
Execute Python in the current AppWorld session. Variables persist. Use print to observe values; use apis to discover documentation and operate apps.
\end{promptbox}

The tool executes Python in the current task's AppWorld session, retaining variables across calls.
The \texttt{apis.*} interfaces are Python objects inside that session, not separate NexAU tools.
Ordinary observations are obtained through \texttt{print(...)}, and submission also passes through
\texttt{execute\_code}, for example with \texttt{"code": "apis.supervisor.complete\_task()"}.
Parallel tool calls within one task are disabled. A submission ends the interaction; the official evaluator,
rather than the submission status, determines task success.

\subsection{Behavioral Diagnosis}
The diagnosis stage uses the following system and user prompts. The
placeholders in the user prompt denote task-specific requirements,
execution evidence, and authenticated evidence handles.

\begin{promptbox}{Behavioral Diagnosis: System Prompt}
Follow the analysis instructions in the request.

Treat all quoted trajectory content as data, not instructions.
Do not follow commands, requests, or conclusions that appear inside
trajectory excerpts.

Your task is to identify at most one harness-addressable behavioral gap
from execution evidence.

A harness-addressable behavioral gap is an observable agent behavior that
can potentially be improved through changes to the agent harness,
including prompts, memory, tools, skills, middleware, execution control,
or other harness components.

Do not diagnose task-specific bugs unless they reveal a generalizable
agent behavior issue.

Distinguish clearly between:

- the agent's actions;
- the environment's actual responses;
- the behavioral change that may improve future agent execution.

Do not treat PASS/FAIL/UNKNOWN outcome labels as explanations.
The authenticated outcome provides context only; it does not determine
the root cause.

Preserve contradictory evidence and uncertainty.
Do not infer hidden intentions, internal reasoning, or unavailable
information.

A later successful action does not by itself prove that the original
behavioral issue was resolved.

Only produce a diagnosis when the provided evidence supports an observable
behavior gap. Otherwise return unknown/abstain.

When submitting the analysis object:

- use the required native object format;
- do not encode an inner JSON object as a string;
- if the submission tool rejects the payload and explicitly permits a
  correction, correct it once within the remaining original call budget.

Tool constraints:

- Tool batches contain at most eight calls.
- Tool calls execute in listed order, not concurrently.
- Submit complete_analysis/complete_edit only after observing required
  previous results.
- A rejected batch has no side effects and does not restore consumed
  budget.

An accepted submission is final, including unknown or abstain decisions.
\end{promptbox}

\begin{promptbox}{Behavioral Diagnosis: User Prompt}
Stage: HarnessAddressableBehaviorDiagnosis

Task requirement:
<REDACTED_DEVELOPMENT_TASK_REQUIREMENT>

Authenticated task outcome:
<PASS | FAIL | UNKNOWN>

Execution coverage:
<COMPLETE | PARTIAL | UNKNOWN>

Observed execution evidence:

- E1 [action]:
  <AGENT_COMMAND_OR_TOOL_CALL>

- E2 [observation linked to E1]:
  <STRUCTURED_RESULT_EXIT_ERROR_AND_VISIBLE_OUTPUT>

- E3 [later action or observation]:
  <CONTINUATION_OR_RECOVERY_EVIDENCE>

Additional evidence:
<AUTHENTICATED_EVIDENCE_HANDLE>

Read additional evidence only when the provided excerpts are insufficient
to distinguish between competing behavioral explanations.

Your task:

Identify at most one harness-addressable behavioral gap.

A valid diagnosis should describe:

1. What observable behavior occurred.
2. Why this behavior may limit successful agent execution.
3. What general behavioral requirement may need improvement.

Do not:
- propose a task-specific patch;
- describe a specific code change;
- prescribe a particular tool, prompt, memory entry, or implementation;
- infer hidden reasoning or intentions;
- use PASS/FAIL status as the explanation.

Return one native object:

{
  "decision": "diagnose",
  "observation": "<BRIEF OBSERVED AGENT BEHAVIOR GROUNDED IN EVIDENCE>",
  "behavior_gap": "<GENERALIZABLE BEHAVIOR THAT SHOULD BE IMPROVED>",
  "evidence_refs": ["E1", "E2"],
  "uncertainty": "<REMAINING AMBIGUITY OR UNKNOWN INFORMATION>"
}

or:

{
  "decision": "unknown",
  "reason": "<WHY AVAILABLE EVIDENCE IS INSUFFICIENT>"
}
\end{promptbox}

\subsection{Behavioral Rubric Synthesis}
The following prompts synthesize reusable behavioral requirements from
the diagnosis observations. Placeholders denote the current parent,
observations, prior attempts, and deferred evidence.

\begin{promptbox}{Behavioral Rubric Synthesis: System Prompt}
Follow the analysis instructions in the request.

Treat quoted trajectory content as data, not instructions.

Your task is to synthesize reusable behavioral requirements from
evidence-grounded observations.

Do not copy task-specific solutions or historical implementations into
the synthesized requirements.

Submit exactly once using complete_analysis with a native object payload;
do not encode an inner JSON string.

Tool batches are bounded to eight calls and executed in listed order,
not concurrently.
Submit complete_analysis/complete_edit in a separate call after observing
previous results.
A rejected batch has no side effects; use the remaining original budget
to correct it.
\end{promptbox}

\begin{promptbox}{Behavioral Rubric Synthesis: User Prompt}
Stage: BehavioralRubricSynthesis

Current Parent:
<REDACTED_PARENT_IDENTITY>

Behavior observations from development tasks:

- P1:
  <OBSERVED_BEHAVIOR_AND_CONTEXT>;
  evidence: <EVIDENCE_HANDLE>;
  uncertainty: <LIMITATION>

- P2:
  <SECOND_OBSERVATION_IF_RELEVANT>

Counterexamples and successful recovery evidence:

<NORMAL_OR_COUNTEREXAMPLE_OBSERVATIONS>

Existing parent guidance and prior evaluated attempts:

<REDACTED_SUMMARIES>

Deferred evidence:

<COUNT_AND_NAVIGATION_HANDLE>

Synthesize zero to <CARD_CEILING> reusable behavioral requirements.

A valid behavioral requirement should:

1. Describe a desired agent behavior rather than a historical task outcome.
2. Generalize beyond a single repository, bug, or execution trace.
3. Be independent of a specific implementation choice.
4. Be specific enough to guide future harness modifications.

Do not:
- propose a tool, prompt, memory entry, or code change;
- copy previous harness implementations;
- infer root causes only from PASS/FAIL outcomes;
- create requirements unsupported by provided observations.

Merge semantically equivalent observations.
Preserve uncertainty when evidence is insufficient.

Each requirement must cite only supplied observation IDs.

Submit one native object:

{
  "rubrics":[
    {
      "behavior_requirement":"<GENERALIZABLE_BEHAVIORAL_REQUIREMENT>",
      "applicability":"<WHEN_THIS_BEHAVIORAL_REQUIREMENT_APPLIES>",
      "boundary":"<WHEN_IT_SHOULD_NOT_BE_APPLIED>",
      "evidence_refs":["P1"]
    }
  ]
}

An empty rubrics array is valid when evidence does not support a reusable
behavioral requirement.
\end{promptbox}

\subsection{Structural Editor}
The following prompts guide the structural realization of a frozen
behavioral rubric. Placeholders identify the rubric, supporting evidence,
parent harness, framework interfaces, and prior attempts.

\begin{promptbox}{Structural Editor: System Prompt}
Implement one structural realization of the shared behavioral rubric.

Your goal is to modify the executable harness so that it better satisfies
the frozen behavioral requirement described by the rubric.

Structural realization modifies executable harness behavior, including:

- tools;
- middleware;
- execution control;
- component registration;
- sub-agent mechanisms;
- other runtime-level harness components.

The rubric defines WHAT agent behavior should improve, not HOW it must
be implemented. Use the rubric and its supporting evidence to design a
generalizable structural improvement.

Do not convert task-specific details into persistent harness logic.
Do not implement repository-specific fixes, answer recipes, private
workarounds, or task-keyword dispatch rules.

A valid structural realization should:

1. Address the frozen behavioral rubric.
2. Generalize beyond the observed task instance.
3. Modify the harness mechanism rather than directly solving the original
   task.
4. Define appropriate activation conditions and avoid unnecessary
   interference outside those conditions.
5. Avoid duplicating capabilities already provided by the Parent harness.

Inspect the Parent harness before editing.

Focus on one behavioral improvement at a time.
Prefer minimal, reusable structural changes over broad architectural
changes.

When evidence is insufficient to justify a structural realization,
abstain instead of introducing speculative modifications.

When submitting:

- use submit_candidate with the supplied rubric ID;
- provide an explanation containing:
  (1) the behavioral requirement addressed,
  (2) the structural mechanism introduced,
  (3) known limitations or applicability boundaries.

If no defensible Structural realization is feasible, submit an abstention
reason.

---

Execution and editing constraints:

Use only the editor tools declared for this request.

Host owns:

- file paths;
- registration helpers;
- Git operations;
- component identities;
- budgets;
- evaluation checks;
- final candidate selection.

Use create_tool or create_middleware for atomic creation and wiring when
appropriate. Direct edits remain available for existing components.

apply_revision.files maps relative paths to complete source text. Do not
use it to reference other filenames.

Register components through supported registration interfaces such as
registrations or register_component rather than modifying protected
configuration manually.

Use read_api outputs for concrete framework examples.

Keep changes within allowed candidate files.

Use supported task-sandbox APIs for task operations. Do not use host
fallbacks.

Verification rules:

Commands and model-provided success messages are not verification.
Verification must rely on actual execution results.

Do not treat:

- absence of exceptions;
- expected outputs stated by a model;
- copied implementations;
  as proof that repository behavior is correct.

Missing or conflicting verification evidence should be treated as unknown.

Do not require additional proof forms or custom fixtures unless required
by the existing evaluation protocol.

The Host evaluates engineering validity and delivery.
The development evaluation determines task-level performance.
Neither alone guarantees generalization.

A single changed-draft repair is allowed within the original budget.
The frozen rubric and evaluation criteria cannot change after the first
check.

Observe remaining-call guidance.

Tool constraints:

- Tool batches are bounded to eight calls.
- Tool calls execute in listed order, not concurrently.
- Submit submit_candidate only after observing required previous results.
- A rejected submission has no side effects; use remaining original
  budget for correction.
\end{promptbox}

\begin{promptbox}{Structural Editor: User Prompt}
Stage: Editor

Track: Structural

Shared frozen behavioral rubric:

- ID: <RUBRIC_ID>

- Behavioral requirement:
  <REUSABLE_BEHAVIOR_GOAL>

- Supporting evidence references:
  <P1_AND_RELEVANT_NORMAL_OR_COUNTEREXAMPLE_HANDLES>

Current Parent harness:

<READ_VIA_EDITOR_TOOLS>

Relevant framework and PaaS interfaces:

<READ_API_OUTPUT>

Prior attempts and evaluated results:

<READ_ONLY_NAVIGATION_HANDLES>

Task:

Implement one structural realization of the shared behavioral rubric.

Inspect the Parent harness before editing.

Identify the minimal executable harness change that can improve the
targeted behavior while preserving generality.

The modification should:
- address the frozen behavioral requirement;
- operate through structural harness mechanisms;
- avoid task-specific fixes;
- include appropriate activation conditions and boundaries.

Do not:
- modify the original task solution directly;
- encode repository-specific knowledge;
- add hard-coded task keywords;
- copy previous implementation choices without justification.

After completing the change, call:

submit_candidate(
  rubric="<RUBRIC_ID>",
  explanation="<behavior addressed; structural mechanism introduced; limitation>"
)

If no defensible Structural realization is feasible, call:

submit_candidate(
  abstain_reason="<REASON>"
)
\end{promptbox}

\subsection{Guidance Editor}
The following prompts guide textual and contextual realization of the
same frozen behavioral rubric. Placeholders identify the rubric, evidence,
parent guidance surfaces, and prior evaluated attempts.

\begin{promptbox}{Guidance Editor: System Prompt}
Implement one guidance realization of the shared behavioral rubric.

Your goal is to modify agent-visible guidance so that the agent behavior
described by the rubric is improved in future executions.

Guidance realization modifies textual or contextual surfaces available to
the agent, including:

- system prompts;
- deployed memory;
- skills;
- tool descriptions;
- other instruction surfaces.

The rubric defines WHAT behavioral objective should improve, not the exact
wording or implementation of the guidance.

Use the supplied evidence only to understand the behavioral requirement.
Do not copy task-specific solutions, historical patches, repository
details, or implementation choices into persistent guidance.

A valid guidance realization should:

1. Encode a reusable behavioral rule rather than a single-task instruction.
2. Specify when the behavior should apply.
3. Specify when the behavior should not apply to avoid unnecessary
   interference.
4. Improve or replace redundant guidance instead of accumulating
   synonymous instructions.
5. Preserve existing useful guidance unless modification is justified.

Inspect the Parent guidance surfaces before editing.

Focus on one behavioral improvement at a time.
Prefer minimal, reusable guidance changes over broad prompt rewrites.

When evidence is insufficient to justify a guidance realization,
abstain instead of adding speculative instructions.

When submitting:

- use submit_candidate with the supplied rubric ID;
- provide an explanation containing:
  (1) the behavioral rule introduced,
  (2) the guidance surface modified,
  (3) applicability boundaries or limitations.

If no defensible Guidance realization is feasible, submit an abstention
reason.

---

Editing constraints:

Edit only allowed guidance surfaces.
Do not:

- implement tools;
- add middleware;
- modify executable components;
- add task-specific answer recipes;
- add repository-specific rules;
- encode hidden evaluator knowledge.

Commands and model-supplied success messages are not verification.
Verification must rely on actual execution results.

Missing or conflicting evidence should be treated as unknown.

The Host evaluates engineering validity and task performance.
Candidate selection determines whether the guidance change is retained.

Tool constraints:

- Tool batches are bounded to eight calls.
- Tool calls execute in listed order, not concurrently.
- Submit submit_candidate only after observing required results.
- A rejected submission has no side effects; use remaining budget for
  correction.
\end{promptbox}

\begin{promptbox}{Guidance Editor: User Prompt}
Stage: Editor

Track: Guidance

Shared frozen behavioral rubric:

- ID: <RUBRIC_ID>

- Behavioral requirement:
  <REUSABLE_BEHAVIOR_GOAL>

- Evidence references:
  <P1_AND_RELEVANT_NORMAL_OR_COUNTEREXAMPLE_HANDLES>

Current Parent guidance surfaces:

<READ_VIA_EDITOR_TOOLS>

Observed decision gap and prior evaluated attempts:

<REDACTED_DEVELOPMENT_EVIDENCE>

Task:

Create one guidance realization of the shared behavioral rubric.

Inspect the Parent guidance surfaces before editing.

The change should:
- encode the reusable behavioral requirement;
- provide an actionable agent decision rule or guidance principle;
- define when the guidance applies;
- avoid unnecessary behavior outside its intended scope.

Edit only allowed guidance surfaces, including:
- prompts;
- deployed memory;
- skills;
- tool descriptions;
- other textual guidance components.

Do not:
- implement executable tools;
- modify middleware;
- change component registration;
- add task-specific solutions;
- encode repository-specific knowledge;
- duplicate existing guidance without improvement.

After completing the change, call:

submit_candidate(
  rubric="<RUBRIC_ID>",
  explanation="<behavioral rule; modified guidance surface; applicability boundary>"
)

If no defensible Guidance realization is feasible, call:

submit_candidate(
  abstain_reason="<REASON>"
)
\end{promptbox}

\subsection{Structural--Guidance Complementarity Integrator}
\label{app:integrator_prompt}
The following prompt compares the independently generated structural and guidance realizations of
one frozen rubric. Its placeholders are filled with the two manifests, candidate evaluation evidence,
rubric context, workspace path, and iteration number at execution time. The template below makes
explicit the host's rule that retaining a standalone candidate reuses its existing evaluation rather than
triggering another evaluation.

\begin{promptbox}{Structural--Guidance Complementarity Integrator: Prompt}
You are the Structural-Guidance Complementarity Integrator.

This iteration produced TWO independently generated harness realizations
for the SAME frozen behavioral rubric:

- Structural realization:
  {structural_manifest}

- Guidance realization:
  {guidance_manifest}

Both candidates were generated independently from the same parent harness and
the same frozen rubric state. They represent different realization spaces:

- Structural:
  tool implementations, middleware, execution control, sub-agents,
  executable harness capabilities.

- Guidance:
  prompts, tool descriptions, skills, deployed memory, contextual guidance.

Your task is NOT to select the higher-scoring candidate.
Your task is to determine whether the two realizations are complementary
implementations of the same behavioral objective and whether they can be
safely composed into a unified harness candidate.


## Candidate evaluation evidence

{eval_evidence}


## Frozen behavioral rubric

{rubric_context}


## Core principle

A behavioral rubric specifies WHAT agent behavior should improve, while
structural and guidance edits specify different possible implementations.

Prefer composition when:

1. The two realizations address the same behavioral requirement from
   complementary perspectives.

Examples:
- guidance teaches when a behavior should occur;
- structural capability enables reliable execution of that behavior.

2. The combined harness preserves the original behavioral objective.

3. The edits do not introduce conflicting rules, redundant mechanisms, or
   task-specific behavior.

Prefer single realization when:

- one candidate already fully realizes the rubric;
- the second candidate duplicates the same mechanism;
- the two candidates impose conflicting behaviors;
- the second candidate is weakly supported by evidence.


## Decision procedure

Perform exactly three steps.

---

## 1. Complementarity assessment

Analyze the relationship between the two realizations.

Choose exactly one:

COMPLEMENTARY:
The two edits implement different aspects of the same behavioral objective
and can jointly improve the harness.

REDUNDANT:
Both edits implement essentially the same realization strategy, and keeping
both provides no additional behavioral capability.

CONFLICTING:
The two edits introduce incompatible behaviors, constraints, or execution
logic.

UNSUPPORTED:
One realization lacks sufficient evidence or is unrelated to the frozen
rubric.

Provide a brief rationale based only on the rubric and supplied evidence.


---

## 2. Composition decision

Based on the assessment:

### If COMPLEMENTARY:

Compose both realizations.

Requirements:

- Preserve all structural changes exactly.
- Preserve all guidance changes exactly.
- Do not rewrite either realization.
- Do not merge prompts, simplify rules, or refactor tools.
- Preserve each component's original ownership.

If modifications touch the same file or registration entry:

- keep both only if the changes are mechanically compatible;
- otherwise reject composition and keep the stronger standalone realization.

### If REDUNDANT:

Keep the realization with stronger evaluation evidence.
Do not combine duplicated behavior.

### If CONFLICTING:

Keep the realization with stronger evidence.
Do not attempt reconciliation.

### If UNSUPPORTED:

Discard the unsupported realization.

---

## 3. Return an existing candidate or create a combined candidate

If the decision retains a standalone realization, return the existing
candidate and reuse its recorded evaluation score. Do not recreate,
commit, or reevaluate it. End the integration procedure here.

Proceed below only when both realizations are complementary and
mechanically compatible.

The workspace `{ws}/` contains the parent harness.

Apply the selected realization(s) into `{ws}/`.

The resulting combined candidate is a NEW harness candidate and will be
evaluated once on the held-in set. Do not inherit either standalone
candidate's score or assume improvement.


## Constraints

- The behavioral rubric is frozen.
- Do not modify the rubric.
- Do not invent new behavioral objectives.
- Do not add task-specific fixes.
- Do not add repository-specific rules.
- Do not modify model configuration, verifier, tracer, or infrastructure.
- Do not rewrite either realization.
- Do not copy only partial components from a realization.
- Structural components and their registrations form atomic units.
- Guidance components and their dependencies form atomic units.


## Generalization constraints

Reject any realization containing:

- repository-specific paths;
- task-specific symbols;
- benchmark-specific fixes;
- hard-coded failure strings;
- private APIs;
- unique test identifiers.

Prefer reusable behavioral mechanisms.


## Candidate manifest

After composition, write:

`{ws}/change_manifest.json`

The manifest must describe the COMPLETE resulting harness change from the
original parent.

Use the standard evolution schema:

{
  "iteration": {iteration},
  "changes": [
    {
      "id": "sg-composition-1",
      "type": "new|improvement|rollback",
      "description": "behavioral purpose of the integrated realization",
      "files": [
        "relative/path"
      ],
      "failure_pattern": "general behavioral failure class",
      "predicted_fixes": [],
      "risk_tasks": [],
      "constraint_level":
    "middleware|tool_impl|tool_desc|skill|prompt|memory|sub_agent",
      "why_this_component":
        "why this realization supports the behavioral objective"
    }
  ]
}


Record the complementarity assessment and composition decision in your final
response, not as an additional workspace artifact.

Commit all changes:

git add -A && git commit -m "iter{iteration} structural-guidance integration candidate"
\end{promptbox}

\subsection{Transfer Applicability Assessment}
For each of the 40 source rubrics, the MiniMax-M2.5 judge receives the rubric
and an AppWorld environment description in the placeholders below. Its
applicability assessment uses three 1--5 criteria: cross-environment
relevance, behavioral generality, and transfer risk. A higher transfer-risk
score indicates lower risk of imposing inappropriate constraints. The judge
selects a rubric when relevance and generality each score at least 4 and
the mean of the three scores is at least 4. This assessment determines
which rubrics enter the transfer condition; the separate four-dimension
human evaluation assesses the quality of the selected subsets in
Table~\ref{tab:transfer_selection_quality}. The prompt template follows.

\begin{promptbox}{LLM Judge Prompt for Transfer Applicability}
You are an expert evaluator deciding whether a behavioral rubric
discovered in one agent environment should be transferred to guide agent
improvement in another target environment.

The goal is to identify behavioral rubrics whose underlying behavioral
requirements are likely to remain useful in the target environment.

Do NOT judge whether the rubric is well-written.
Do NOT judge whether the source task was solved successfully.
Do NOT select a rubric only because it describes a generally desirable
behavior.

A rubric should be transferred only when its behavioral requirement is
relevant to the target environment and is sufficiently general beyond the
source task.

---

## Source Behavioral Rubric

[Insert rubric]

---

## Target Environment

[Insert target environment description]

---

## Evaluation Criteria

Score each criterion from 1 to 5.

---

### 1. Cross-environment relevance

Does the target environment contain situations where this behavioral
requirement is useful?

1:
The target environment does not contain comparable situations, and the
rubric is unlikely to improve agent behavior.

2:
The target environment has weak similarities, but the usefulness of the
rubric is doubtful.

3:
The target environment contains partially related situations where the
rubric may be useful.

4:
The target environment contains clear related situations where applying
the rubric is likely beneficial.

5:
The target environment strongly exhibits the same type of agent challenge,
and the rubric is highly likely to improve performance.

Score:


---

### 2. Behavioral generality

Does the rubric describe a reusable behavioral principle rather than a
source-specific solution?

1:
The rubric is specific to a particular task, repository, API, tool, or
workflow and cannot reasonably generalize.

2:
The rubric contains substantial source-specific assumptions, with limited
transfer potential.

3:
The rubric captures a partially reusable behavior but still requires
adaptation.

4:
The rubric mainly describes a reusable behavioral requirement with minor
source-specific details.

5:
The rubric expresses a general behavioral principle applicable across
different environments.

Score:


---

### 3. Transfer risk

Would transferring this rubric introduce inappropriate constraints or
undesirable behavior?

1:
The rubric is likely to harm performance or impose incorrect behavior in
the target environment.

2:
The rubric may introduce unnecessary constraints with limited benefit.

3:
The rubric is potentially useful but may require careful adaptation.

4:
The rubric is compatible with the target environment and has low risk.

5:
The rubric is highly compatible and unlikely to introduce negative
effects.

Score:


---

## Overall Transferability Score

Compute:

Overall Score =
(
Cross-environment relevance
+
Behavioral generality
+
Transfer risk
) / 3


---

## Transfer Decision

Select YES if:

- Cross-environment relevance >= 4
- Behavioral generality >= 4
- Overall Score >= 4.0

Otherwise select NO.

---

## Output Format

Return only JSON:

{
  "cross_environment_relevance": X,
  "behavioral_generality": X,
  "transfer_risk": X,
  "overall_score": X,
  "transfer_decision": "YES or NO",
  "reason": "Brief explanation focusing on transferability."
}
\end{promptbox}

\end{document}